\documentclass[10pt,twocolumn,letterpaper]{article}

\usepackage[pagenumbers]{cvpr} % arXiv version

\usepackage{pgfplots}
\pgfplotsset{compat=1.17}
\usepgfplotslibrary{groupplots}
\definecolor{cvprblue}{rgb}{0.21,0.49,0.74}
\usepackage{multirow}
\usepackage[strings]{underscore}

\newcommand{\method}{TouchHub\xspace}
\newcommand{\R}{\mathbb{R}}
\newcommand{\E}{\mathbb{E}}

\usepackage{microtype}
\usepackage{amsthm}
\newtheoremstyle{compact}{3pt}{3pt}{\normalfont}{}{\bfseries}{.}{0.4em}{}
\AtEndPreamble{%
  \theoremstyle{compact}%
  \newtheorem{observation}{Observation}%
  \crefname{observation}{Observation}{Observations}%
  \Crefname{observation}{Observation}{Observations}%
}

\usepackage{algorithm}
\usepackage[noend]{algpseudocode}

\usepackage{iftex}
\ifXeTeX
  \usepackage{fontspec}
\fi

\usepackage[pagebackref,breaklinks,colorlinks,allcolors=cvprblue]{hyperref}

\def\confName{CVPR}
\def\confYear{2027}

\newif\ifwithsuppl
\ifdefined\NOSUPPL
  \withsupplfalse
\else
  \withsuppltrue
\fi

\title{TouchHub: Tactile Retargeting from Human Gloves\\to Dexterous Hands without Retraining}

\author{Junhao Gong$^{1,2}$ \quad Jiawei Lin$^{1}$ \quad Chenze Yu$^{3}$ \quad Chuqiao Lyu$^{1}$ \quad Xiaojun Liang$^{2}$ \quad Wenbo Ding$^{1,\dagger}$\\[2pt]
$^{1}$Tsinghua University \qquad $^{2}$Peng Cheng Laboratory \qquad $^{3}$Harbin Institute of Technology\\[2pt]
{\normalsize $^{\dagger}$Corresponding author: {\tt\small ding.wenbo@sz.tsinghua.edu.cn} \qquad Project page: {\tt\small \href{https://touchhub2027.github.io/}{https://touchhub2027.github.io/}}}}

\begin{document}
\twocolumn[{%
\renewcommand\twocolumn[1][]{#1}%
\maketitle
\begin{center}
\vspace{-1.1em}
\captionsetup{type=figure}
\includegraphics[width=\textwidth]{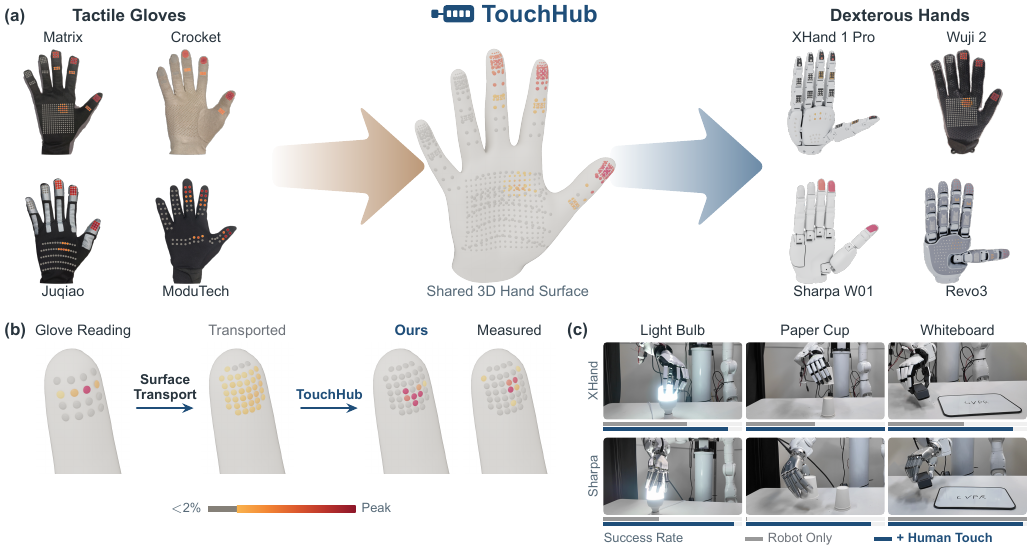}
\captionof{figure}{\textbf{TouchHub retargets tactile demonstrations across sensors.} (a)~Gloves and robot hands share a 3D MANO surface. (b)~A Matrix press, its projection onto Crocket, the TouchHub reconstruction, and the measured Crocket contact. (c)~Robot task success with robot demonstrations alone (gray) or with additional retargeted human demonstrations (blue). A full bar denotes $100\%$.}
\label{fig:teaser}
\end{center}
}]

\begin{abstract}
3D kinematic retargeting transfers human hand motion across robot embodiments, yet tactile signals remain tied to the recording glove. Differences in sensing principles, taxel layouts, and surface coverage make transferring touch from gloves to robot hands difficult. We present TouchHub, a plug-and-play framework that maps human glove touch directly to a robot hand’s native taxels without paired contacts or retraining. TouchHub separates hand geometry from sensor response. It registers sensor layouts on a shared MANO surface to localize contacts, uses a self-supervised within-sensor transformer to sharpen contact footprints, and aligns response scales with a monotone calibrator. Using only 3D layouts and unlabeled touch recordings, the frozen model transfers touch across previously unseen, heterogeneous skins, recovering sharp sub-finger contacts while suppressing cross-finger spillover. Across hands with different sensing principles and taxel layouts, retargeted human touch improves closed-loop manipulation even with few robot demonstrations.
\end{abstract}

\section{Introduction}
\label{sec:intro}

\begin{figure*}[t]
\centering
\includegraphics[width=0.94\textwidth]{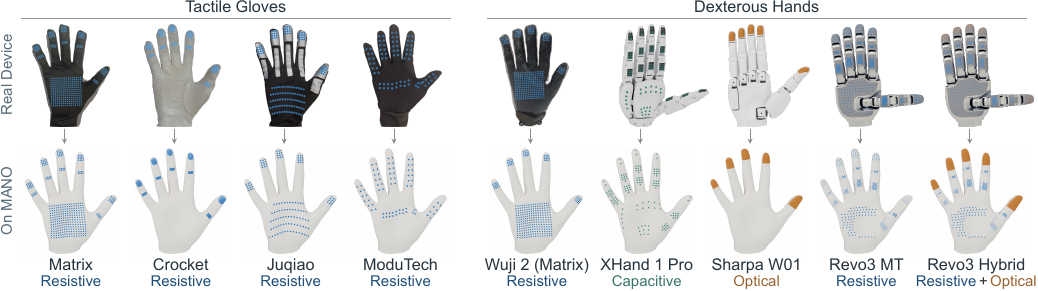}
\caption{\textbf{Taxel layouts on a shared MANO surface~\cite{mano}.} Each column pairs a glove or robot hand (top) with its registered layout (bottom). Blue, teal, and ochre denote resistive, capacitive, and optical sensors, respectively.}
\label{fig:coords}
\end{figure*}

Human demonstrations are a primary engine for scaling dexterous manipulation, as motion retargeting adapts human trajectories across robot embodiments~\cite{dexumi,tactalign}. Once closing fingers hide an object during tasks such as separating nested paper cups or seating a threaded bulb, reliable control also demands sub-finger touch. Wearable gloves capture such contact across large corpora~\cite{spark0,egoexplorer,touchscale} and low-cost arrays~\cite{opentouch}, yet a deployed policy must read the native skin built into its dexterous hand~\cite{xhand,sharpa}. Because gloves and robot skins differ in 3D layout, coverage, and nonlinear response, feeding unaligned human touch into control can degrade closed-loop success below robot-only training~\cite{tacross,tactalign}.

Existing tactile co-training pipelines bridge this gap via added hardware, force rigs, or latent interfaces. Hardware-standardized setups fit shared gloves~\cite{osmo,touchscale}, matched fingertip sensors~\cite{touchbridge,dexumi}, or custom region-correspondent skins~\cite{sota} onto robots, rather than reading the resistive, capacitive, magnetic, or optical skins built into commercial hands~\cite{xhand,sharpa,sparshskin}. Force-calibration methods require pneumatic or load-cell rigs~\cite{fact,opentac}, while fingertip wrench~\cite{fact} and 1D force~\cite{vistacalign} summaries discard full-hand taxel footprints. Cross-sensor models rely on paired contacts~\cite{tactx,htt}, twin-object teleoperation~\cite{unitachand}, object-and-pose fingertip pseudo-pairs~\cite{tactalign}, or depth-mediated visuotactile fingertip generation~\cite{crosssensortouch}, while latent~\cite{t3}, anatomical-zone~\cite{medex}, and slot~\cite{ftp1} encoders replace native taxel inputs and need fine-tuning for unseen layouts~\cite{ftp1}.

We ask whether human touch can be retargeted into native robot taxels as directly as hand kinematics so human and robot demonstrations share one unmodified tactile input layer. Projecting vendor 3D layouts onto a shared MANO mesh~\cite{mano,unitachand,ttp} localizes presses across resistive, capacitive, and optical skins in our tests with zero learned weights (\cref{fig:coords}), yet leaves two physical errors (\cref{fig:teaser}b, \cref{fig:threshfail}). Resampling across mismatched densities spreads a compact press onto untouched neighboring fingers, while a fixed cutoff erases light contact onsets and clips the weaker finger in two-finger pinches. Readings remain on the source sensor's nonlinear curve, so a linear gain overestimates the upper end of XHand readings during bulb screwing. Unpaired translators~\cite{cyclegan,dfm} fail to fix both errors on our benchmarks because grasps from the same task phase land tens of millimeters apart and spatial distribution matching shifts true press sites.

Where a press lands is geometric; how it reads is sensor-specific. Guided by this observation, we introduce \textbf{\method{}}, a plug-and-play tactile retargeting framework that maps glove recordings directly into native robot taxels by decoupling each window on the shared 3D surface into spatial footprint and response intensity (\cref{fig:teaser}a, \cref{fig:method}). A monotone scalar calibrator uses three unlabeled quantiles to align nonlinear response curves over shared hand regions, while a local surface transformer learns within each sensor to sharpen diffused footprints around the geometric press center. Using only vendor 3D layouts and unlabeled touch recordings without scripted calibration motions, frozen \method{} onboards unseen sensor families, dexterous hands, and public glove datasets with zero gradient steps, recovering sharp sub-finger contacts while suppressing cross-finger spillover. On capacitive XHand 1 Pro and optical Sharpa W01 hands (\cref{fig:teaser}c), co-training policies directly on retargeted human touch reaches $90\%$--$100\%$ closed-loop success across tasks and remains effective in low-data robot regimes, consistently outperforming \emph{Human touch masked} and an FTP-1-style zone encoder~\cite{ftp1} implemented in our policy backbone.

Our main contributions are threefold.
\begin{itemize}[leftmargin=*,itemsep=1.5pt,topsep=2pt]
    \item We introduce \textbf{\method{}}, which pairs zero-weight 3D surface transport for contact localization with self-supervised within-sensor footprint restoration and monotone response scale calibration (\cref{sec:prelim,sec:method}).
    \item Frozen \method{} onboards unseen sensor families, dexterous hands, and external human-glove datasets from vendor 3D layouts and unlabeled touch data without scripted calibration motions or gradient updates (\cref{sec:fidelity,sec:zeroshot}).
    \item Native-taxel retargeting turns off-the-shelf human glove demonstrations into effective closed-loop co-training data across three contact-rich tasks on two heterogeneous dexterous hands, including scarce-data regimes (\cref{sec:policy}).
\end{itemize}

\section{Related Work}
\label{sec:related}

\paragraph{Human-to-robot dexterous and tactile co-training.}
Hand modeling~\cite{mano} and motion retargeting~\cite{dexumi} adapt human motion to robots, while gloves measure contact~\cite{spark0,egoexplorer,egopressure}---including low-cost arrays~\cite{opentouch}---and vision models infer touch from video~\cite{egopressure,hope,egotac}. Bridging deployment skins remains harder: hardware-standardized setups mount shared gloves~\cite{osmo,touchscale}, matched fingertip arrays~\cite{touchbridge}, or region-correspondent skins~\cite{sota}; force rigs calibrate per-taxel overlap~\cite{opentac} or 6D fingertip wrenches~\cite{fact}, while per-task 1D fingertip transport~\cite{vistacalign} and wrench summaries~\cite{fact} omit full-hand footprints. Learned mappings use co-located presses or depth-mediated visuotactile fingertip generation~\cite{crosssensortouch}, twin-object teleoperation~\cite{unitachand}, object-and-pose pseudo-pairs~\cite{tactalign}, or multi-condition contrast~\cite{tacross}. \method{} retargets 3D taxels without force rigs, paired contacts, or task fitting.

\paragraph{Multi-sensor tactile representations and policies.}
Multi-sensor models learn unified embeddings or masked self-distilled features~\cite{unitouch,anytouch,t3,sparsh,sparshskin,tactx,htt}, including concurrent LingBot-Touch~\cite{lingbottouch}, map channels onto MANO~\cite{unitachand,ttp}, anatomical grids~\cite{touchannotator}, or shared-encoder zones~\cite{medex}, or route inputs into $24$ slots ($15$ hand, $6$ wrench, $3$ reserved in FTP-1~\cite{ftp1}). Policies over latent, grid, or slot tokens replace native robot taxel inputs and need labeled data to adapt slot projections to unseen layouts~\cite{ftp1}. \method{} translates upstream into native taxels so policies share one unmodified input layer.

\paragraph{Unpaired distribution alignment and internal restoration.}
Unpaired translators and flow-transport models~\cite{cyclegan,cut,unsb,rectifiedflow,dfm} plus Gromov--Wasserstein matching~\cite{memoli2011,peyre2019,pot} align domain distributions, whereas internal downsampling pairs~\cite{zssr}, further-corrupted observation training~\cite{ambientdiffusion}, and target-statistic normalization~\cite{adabn} adapt signals without cross-domain pairs. Because grasps from one task phase hit distinct sub-finger sites, spatial marginal matching shifts centroids; \method{} restores footprints within each sensor and uses marginals only for 1D shared-region scale.

\section{3D Surface Transport and Residual Errors}
\label{sec:prelim}

Given a $W$-frame tactile window $\mathbf{x}_a \in \R^{W \times N_a}$ ($W{=}8$ at $60\,$Hz) on source glove $a$, we synthesize native robot taxel readings $\hat{\mathbf{x}}_b \in \R^{W \times N_b}$ aligned to skin $b$'s 3D layout and response distribution. Operating upstream of any tactile encoder, \method{} converts human episodes offline once so a policy trains through its unmodified native-taxel input layer and runs on real robot readings with zero deployment overhead.

\begin{figure}[tb]
\centering
\includegraphics[width=\linewidth]{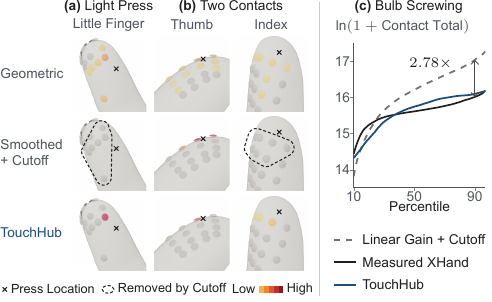}
\caption{\textbf{Effects of thresholding and linear gain.} (a,b)~A light press and a two-finger pinch transferred from Crocket to Matrix under unsmoothed ($\sigma{=}0$) and thresholded ($\sigma{=}3\,$mm) transport versus \method{}. Crosses locate the stylus tips and dashed outlines mark contacts lost to thresholding. Colors share a scale within each example. (c)~Log contact totals for retargeted Juqiao and measured XHand bulb demonstrations. The arrow gives the 90th-percentile ratio in original reading units.}
\label{fig:threshfail}
\end{figure}

\subsection{Zero-Weight 3D Surface Transport}
\label{sec:georet}
We align sensor locations by registering each skin's vendor 3D layout $\mathcal{L}_d$ (taxel centers, surface normals, patch areas, and instrumented surface region $\mathcal{C}_d$) onto a shared $778$-vertex MANO hand mesh~\cite{mano,unitachand,ttp} (\cref{fig:coords}). From unlabeled touch recordings on sensor $d$, we extract per-channel resting median $\rho_j$, idle noise floor $\eta_j$, and high-load range $q_d$ to isolate denoised active readings $\bar{x}_{\tau j} = (x_{\tau j}-\rho_j)\,\mathbf{1}[x_{\tau j}-\rho_j > \eta_j]$ (percentiles in the supplementary material).

Zero-weight \emph{3D surface transport} $\mathcal{T}_{a \to b}$ splats $\bar{\mathbf{x}}_a / q_a$ onto MANO vertices inside $\mathcal{C}_a$ via a geodesic Gaussian kernel ($\sigma{=}3\,$mm) and averages over each target patch, leaving zones outside $\mathcal{C}_a$ at zero. Operating in geodesic distance along the hand mesh rather than 3D Euclidean distance prevents signal from jumping across free space between adjacent or opposing fingers. Normalizing active windows to unit sum yields the initial target footprint $\mathbf{s}_0 = \mathcal{T}_{a \to b}(\bar{\mathbf{x}}_a)$.

\paragraph{Footprint spillover and nonlinear scale mismatch.}
\label{sec:sensitivity}
While $\sigma{=}3\,$mm surface transport already localizes $74.3\%$ of single presses within $10\,$mm (\cref{tab:main}), it spreads a native $4.9$-taxel press across $62.6$ target channels ($0.534$ untouched-finger false activation). \Cref{fig:threshfail}a,b compares unsmoothed transport ($\sigma{=}0$) with thresholded $3\,$mm transport on tracked presses: a fixed cutoff trims spillover at the cost of erasing light contacts and clipping weaker pinch fingers, whereas \method{} achieves $73.1\%$ $10\,$mm localization while restoring a compact $4.9$-taxel footprint. Nonlinear scale mismatch also skews high loads (\cref{fig:threshfail}c): at the 90th percentile of bulb recordings, linear gain produces $2.78\times$ the measured XHand contact total versus $1.09\times$ for \method{}.

\subsection{Unpaired Spatial Drift vs.\ Shared-Region Scale}
\label{sec:weak}
Unpaired domain translation~\cite{dimension} could match glove recordings by task stage, yet two operators grasping an object in the same phase touch different points on the finger. Let $c$ group windows by task, hand, progress bin, and intensity band, and let $P_d^c$ denote the 3D contact centroid distribution on sensor $d$. Directly from the $1$-Wasserstein coupling definition~\cite{peyre2019}, any cross-sensor map $F$ matching phase-conditioned distributions, $F_\# p_a(\cdot \mid c) = p_b(\cdot \mid c)$, incurs mean centroid drift
\begin{equation}
\E\!\left[\|\mathrm{loc}(F(\mathbf{x}))-\mathrm{loc}(\mathbf{x})\|_2 \mid c\right] \ge W_1(P_a^c,P_b^c).
\label{eq:drift-bound}
\end{equation}
Empirically across our rig gloves, cross-sensor $W_1(P_a^c, P_b^c)$ reaches $45$--$48\,$mm against an $8\,$mm split-half baseline on the same glove, creating $37$--$40\,$mm excess spatial drift. Footprint sharpening must therefore stay strictly within each sensor rather than matching unpaired spatial marginals across devices.

By contrast, those same buckets $c$ explain $95\%$--$98\%$ of scalar log-intensity variance. Summing active readings over shared coverage $\mathcal{C}_a \cap \mathcal{C}_b$ excludes unshared zones, such as a glove's palm when targeting a hand with fingertip-only sensing, and tracks overall grasp load regardless of sub-finger placement. Because each sensor's shared-region response increases strictly with grasp load, matching 1D marginals preserves weak-to-strong contact ordering without pointwise pairs (proof in the supplementary material).

\section{TouchHub}
\label{sec:method}

\begin{figure*}[t]
\centering
\includegraphics[width=0.85\textwidth]{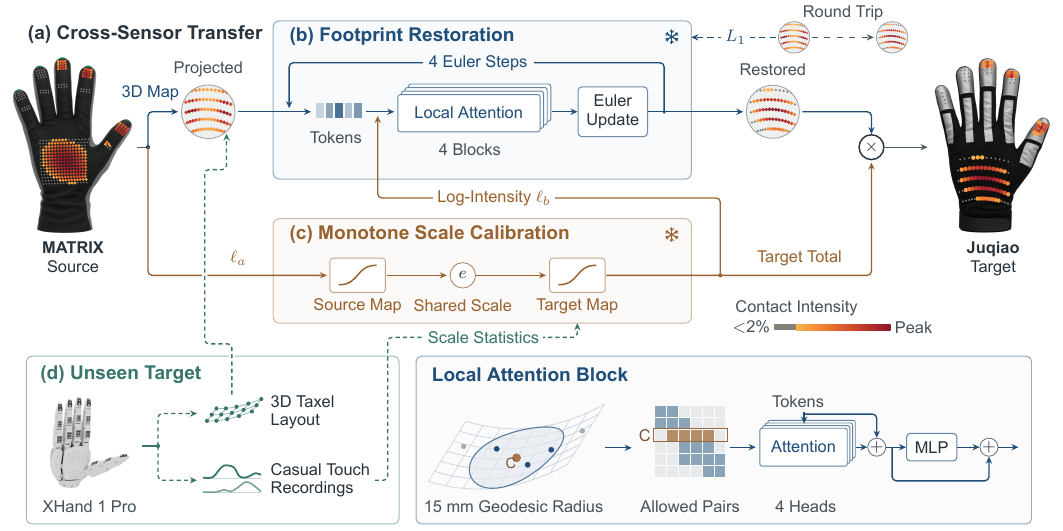}
\caption{\textbf{Retargeting a press from Matrix to Juqiao.} (a)~Projection onto the Juqiao layout. (b)~Local attention restores the contact footprint. (c)~Scale calibration supplies the target intensity for restoration. (d)~An unseen skin supplies its layout and unlabeled touch recordings.}
\label{fig:method}
\end{figure*}

\method{} operationalizes this separation by decomposing each denoised window $\bar{\mathbf{x}}$ into mean per-frame intensity $I = \frac{1}{W}\|\bar{\mathbf{x}}\|_1$ and a unit-sum spatiotemporal footprint $\mathbf{s} = \bar{\mathbf{x}} / \|\bar{\mathbf{x}}\|_1$ ($\mathbf{s} \ge 0$, $\|\mathbf{s}\|_1 = 1$). The two networks have separate weights. The scale network estimates $I_b$, and the footprint network uses $\ell_b=\log(1+I_b)$ to restore $\hat{\mathbf{s}}_b$ (\cref{fig:method}a). Their outputs give the native target readings
\begin{equation}
\bar{\mathbf{x}} = W I\,\mathbf{s}, \qquad \hat{\mathbf{x}}_b = W I_b\,\hat{\mathbf{s}}_b.
\label{eq:decomp}
\end{equation}

\subsection{Within-Sensor Footprint Restoration}
\label{sec:shape}
To sharpen diffused footprints on $\mathcal{L}_b$ without paired cross-sensor contacts, we construct exact self-supervised training pairs within each sensor $d$ (\cref{fig:method}b). Transporting a clean footprint $\mathbf{s}_1$ on sensor $d$ through an intervening layout $d'$ and back onto $d$ gives
\begin{equation}
\mathbf{s}_0 = \mathcal{T}_{d' \to d}\!\left(\mathcal{T}_{d \to d'}(\mathbf{s}_1)\right).
\label{eq:selfsup}
\end{equation}
This round trip reproduces cross-layout resampling blur and density bottlenecks while keeping $\mathbf{s}_1$ as the exact ground-truth target on $d$. Injecting synthetic neighbor crosstalk and random anatomical segment masking during training teaches the model to distinguish blurred contact tails from uninstrumented holes, preventing hallucinated signal outside source coverage. Crucially, the intervening layout $d'$ need not come from a real device: Poisson-disk layouts sampled directly on MANO train footprint restoration without any second real glove (\cref{sec:ablation}).

Following direct-iteration endpoint prediction along linear interpolants~\cite{indi} $\mathbf{s}_t = (1-t)\mathbf{s}_0 + t\mathbf{s}_1$ ($t \sim \mathcal{U}(0,1)$), our shared local surface transformer $f_\theta$ predicts clean footprints projected onto the covered-channel simplex under our $L_1$ loss, conditioned on log intensity $\ell = \log(1+I)$. Conditioning on $\ell$ lets $f_\theta$ distinguish genuine broad deformation under heavy load from resampling blur around a light touch. Each taxel token embeds its $W$-frame trajectory, 3D surface geometry, local neighbor density, coverage mask, and $\ell$, attending strictly within a $15\,$mm geodesic neighborhood on MANO so opposing fingertips cannot leak signal across free space during pinches. At inference on $\mathcal{L}_b$, four Euler steps from $\mathbf{s}_0 = \mathcal{T}_{a \to b}(\bar{\mathbf{x}}_a)$ conditioned on calibrated target log intensity $\ell_b$ progressively gather diffused mass onto $\hat{\mathbf{s}}_b$.

\begin{table*}[t]
\centering\footnotesize
\setlength{\tabcolsep}{5pt}
\caption{Contact localization and reading accuracy across 12 transfer directions (shared MANO layouts, three seeds; \emph{-style} and \emph{Transport +} rows denote our taxel-space baseline adaptations). Same-skin split-half references are 0.775 for 10\,mm accuracy, 0.438 for two-finger accuracy, and 0.17 for log-reading error.}
\label{tab:main}\label{tab:readings}
\begin{tabular}{@{}l cccc@{}}
\toprule
Method & 10\,mm accuracy\,$\uparrow$ & Two-finger accuracy\,$\uparrow$ & False activation\,$\downarrow$ & Log-reading error\,$\downarrow$ \\
\midrule
Geometric transport (no learned weights) & \textbf{0.743} & \textbf{0.388} & 0.534 & 1.54 \\
FACT-style (per-finger pooling on full-hand taxels)~\cite{fact} & 0.173 & 0.046 & 0.546 & 1.42 \\
OpenTac-style (area overlap)~\cite{opentac} & 0.620 & 0.288 & 0.082 & 0.86 \\
Transport + DFM (flow on $\mathbf{s}_0$)~\cite{dfm} & 0.074 & 0.122 & 0.678 & 2.83 \\
Transport + CycleGAN (residual on $\mathbf{s}_0$)~\cite{cyclegan} & 0.215 & 0.096 & 0.420 & 1.60 \\
Transport + threshold ($0.05$ + linear gain) & 0.679 & 0.282 & 0.102 & 0.93 \\
\midrule
TouchHub & 0.731 & 0.377 & \textbf{0.076} & \textbf{0.60} \\
\bottomrule
\end{tabular}
\end{table*}

\subsection{Shared-Region Monotone Scale Calibration}
\label{sec:intensity}
With contact geometry localized on $\mathcal{L}_b$, we calibrate intensity over shared coverage $\mathcal{C}_{ab} = \mathcal{C}_a \cap \mathcal{C}_b$ (\cref{fig:method}c), writing $\ell_{d\mid ab} = \log(1 + \frac{1}{W}\|\bar{\mathbf{x}}_d|_{\mathcal{C}_{ab}}\|_1)$. Dense empirical quantile tables overfit sparse tails on short unlabeled recordings; we instead summarize active $\ell_{d\mid ab}$ values by three robust quantiles $\mathbf{c}_d(\mathcal{C}_{ab}) = (\mu, \sigma, \gamma)$: median $\mu = Q_{0.5}$, interdecile spread $\sigma = Q_{0.9}-Q_{0.1}$, and asymmetry $\gamma = (Q_{0.9}+Q_{0.1}-2Q_{0.5})/\sigma$, capturing sensitivity, dynamic range, and saturation.

Motivated by shared-hub flow composition~\cite{flowbind} and 1D conditional flow transport~\cite{otcfm,hertrich2025}, our monotone scalar ODE $\omega_\phi$ standardizes $\ell$ via $(\mu, \sigma)$ and modulates its velocity field by $\gamma$ to regress full-skin statistics $\mathbf{c}_d(\mathcal{C}_d)$ toward our pooled phase-bucket centers $e$ during pretraining. Because smooth 1D ODE trajectories cannot cross, each $\mathbf{c}$-conditioned map $\Psi(e;\,\mathbf{c})$ is strictly increasing and invertible without isotonic projection. Writing $\Psi_{d\mid ab}(e) = \Psi(e;\,\mathbf{c}_d(\mathcal{C}_{ab}))$, translating from $a$ to $b$ maps shared-region intensity into target units:
\begin{equation}
\ell_b = \Psi_{b\mid ab}\!\big(\Psi_{a\mid ab}^{-1}(\ell_{a\mid ab})\big), \qquad \frac{\partial \Psi(e;\,\mathbf{c})}{\partial e} > 0.
\label{eq:scale-hub}
\end{equation}
Evaluating $\Psi_{b\mid ab} \circ \Psi_{a\mid ab}^{-1}$ on a cached $256$-point monotone grid guarantees zero order flips, while windows with $\|\bar{\mathbf{x}}_a|_{\mathcal{C}_{ab}}\|_1{=}0$ stay at $\rho_b$. Setting $I_b = \exp(\ell_b)-1$, recombining $W I_b \hat{\mathbf{s}}_b$ via \cref{eq:decomp}, gating below $\eta_b$, and restoring $\rho_b$ yields the retargeted native readings.

\subsection{Zero-Retraining Sensor Onboarding}
\label{sec:onboarding}
Onboarding an unseen glove or robot skin $n$ requires no paired contacts, scripted calibration motions, or gradient steps (\cref{fig:method}d). Given its 3D layout $\mathcal{L}_n$ and unlabeled touch recordings from ordinary interaction, we extract idle baselines, compute shared-region quantiles $\mathbf{c}_a(\mathcal{C}_{ab}), \mathbf{c}_b(\mathcal{C}_{ab})$ to cache each pair's $256$-point monotone grid, and translate with $f_\theta$ and $\omega_\phi$ frozen.

\section{Experiments}
\label{sec:results}

We evaluate four questions central to human-to-robot tactile co-training: whether \method{} accurately localizes sub-finger contacts while removing spillover and aligning nonlinear response scales (\cref{sec:fidelity}), onboards unseen sensor families, dexterous hands, and glove corpora with zero gradient steps (\cref{sec:zeroshot}), improves closed-loop manipulation across heterogeneous dexterous hands (\cref{sec:policy}), and benefits from decoupled stages and within-sensor supervision (\cref{sec:ablation}).

\begin{figure*}[t]
\centering
\includegraphics[width=0.95\textwidth]{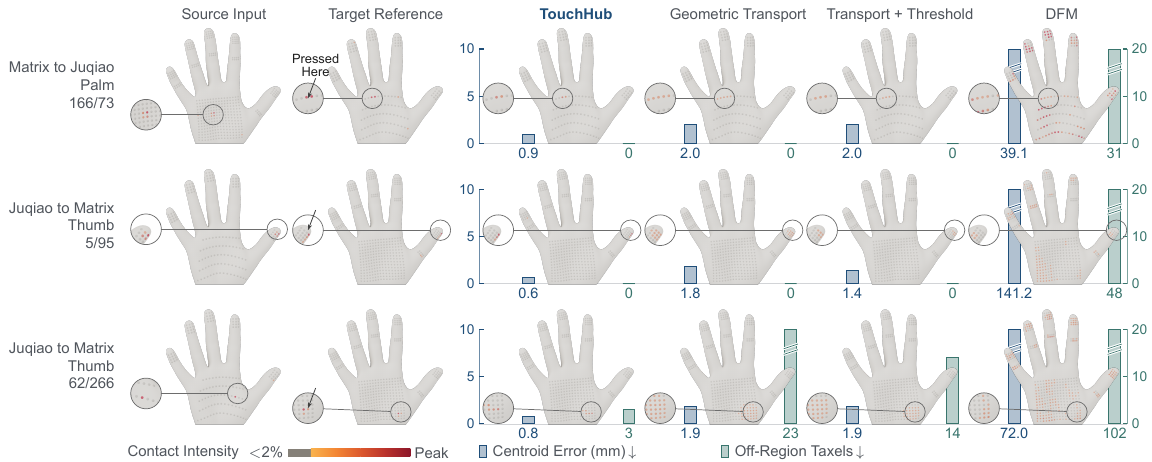}
\caption{\textbf{Held-out presses on the palm, thumb pad, and thumb border.} Each row shows the source and measured target alongside \method{}, geometric transport, transport with thresholding, and DFM. Bars show centroid error (mm) and the number of active taxels outside the pressed region. Slashes mark values above the axis limit.}
\label{fig:rigqual}
\end{figure*}

\subsection{Experimental Setup}
\label{sec:setup}

\paragraph{Hardware and datasets.}
We test all $12$ ordered transfers among four resistive rig skins: knitted conductive-yarn Matrix ($460$ taxels) and robot-mounted Wuji~2 ($320$ taxels), plus printed-film Juqiao ($256$ taxels) and palm-free Crocket ($300$ taxels). Holding out both knitted Matrix skins evaluates zero-retraining transfer across distinct transducer physics. We further onboard capacitive XHand 1 Pro~\cite{xhand}, optical visuotactile Sharpa W01~\cite{sharpa}, an unseen ModuTech glove ($96$ taxels), and three public glove corpora: $880$-taxel TouchScale~\cite{touchscale}, resistive Wuji Glove recordings in EgoExplorer~\cite{egoexplorer,wujiglove}, and HumanTouch (Spark-0)~\cite{spark0}. \Cref{fig:coords} illustrates layout registration. The supplementary device inventory lists all evaluated skins and datasets. Rig skins refine vendor layouts once on a static mannequin for stylus tracking, while unseen dexterous hands and public gloves use raw vendor CAD or layout files shared across baselines.

\paragraph{Metrics.}
An optically tracked $16\,$mm stylus presses $144$ sites on a 3D-printed MANO hand ($1{,}140$ rank-matched $3\,$mm test pairs plus composed two-finger pinches across $3$ seeds) to measure single- and two-finger $10\,$mm localization accuracy ($\uparrow$) and same-site log-reading error ($\downarrow$). On live demonstrations, $12$ Manus joints identify untouched fingers ($>15\,$mm clearance) for untouched-finger false activation (FA~$\downarrow$), alongside source-to-target 3D centroid drift on MANO ($\downarrow$) and autonomous closed-loop task success ($\uparrow$).

\subsection{Cross-Sensor Signal Fidelity}
\label{sec:fidelity}\label{sec:readings}\label{sec:loc}

\paragraph{Quantitative comparison across paradigms.}
\Cref{tab:main} separates what geometry resolves from what learning improves across $12$ rig directions. Stage-1 surface transport already localizes single- and two-finger contacts ($0.743$ and $0.388$), yet spreads $4.9$-taxel presses across $62.6$ channels ($0.534$ FA, $1.54$ error). UniTacHand~\cite{unitachand} uses paired twin-object teleoperation absent in unlabeled glove corpora, while our cross-skin nearest-neighbor readout on frozen official Sparsh-skin~\cite{sparshskin} features reaches only $0.075$ $10\,$mm accuracy (supplementary material). Among our taxel-space baseline adaptations, per-finger normal-sum pooling (\emph{FACT-style}~\cite{fact}) collapses sub-finger location ($0.173$), $q_d$-normalized MANO overlap (\emph{OpenTac-style}~\cite{opentac}) erases $10.3\%$ of light presses ($0.620$), and surface-projected DFM~\cite{dfm} ($0.074$) and CycleGAN~\cite{cyclegan} ($0.215$) shift contacts across fingers (\cref{eq:drift-bound}). Fixed thresholding ($0.679$ single, $0.282$ two-finger, $0.93$ error) erases $7.7\%$ of presses. Isotropic geodesic smoothing preserves first-moment press centroids without gating ($0.743$), whereas \method{} trades a $0.012$ shift from target noise-floor gating ($1.2\%$ faint edge presses zeroed vs.\ $7.7\%$ under fixed thresholding) to cut FA $7\times$ to $0.076$, restore compact $4.9$-taxel footprints, and lower reading error to $0.60$ ($0.731$ single, $0.377$ two-finger).

\begin{table}[tb]
\centering\footnotesize
\caption{Geometric transport and TouchHub on unseen skins. Rig results average over source and target roles, except for single-glove reading error (median over 12 directions). New devices use frozen networks, vendor CAD, and unlabeled touch recordings without scripted calibration motions. The HumanTouch test holds out the human-worn Matrix glove.}
\label{tab:unseen}
\setlength{\tabcolsep}{1.5pt}
\begin{tabular}{@{}l cc cc cc@{}}
\toprule
 & \multicolumn{2}{c}{10\,mm accuracy\,$\uparrow$} & \multicolumn{2}{c}{False activation\,$\downarrow$} & \multicolumn{2}{c}{Reading error\,$\downarrow$} \\
\cmidrule(lr){2-3}\cmidrule(lr){4-5}\cmidrule(l){6-7}
Held-out rig skins & Geom. & Ours & Geom. & Ours & Geom. & Ours \\
\midrule
Both Matrix skins & \textbf{0.745} & 0.729 & 0.568 & \textbf{0.062} & 2.10 & \textbf{0.69} \\
One rig glove & \textbf{0.743} & 0.728 & 0.534 & \textbf{0.087} & 1.54 & \textbf{0.67} \\
\bottomrule
\end{tabular}

\vspace{2pt}
\setlength{\tabcolsep}{3.2pt}
\begin{tabular}{@{}l cc cc@{}}
\toprule
 & \multicolumn{2}{c}{3D drift (mm)\,$\downarrow$} & \multicolumn{2}{c}{False activation\,$\downarrow$} \\
\cmidrule(lr){2-3}\cmidrule(l){4-5}
New device & Geom. & Ours & Geom. & Ours \\
\midrule
XHand 1 Pro~\cite{xhand} & 14.8 & \textbf{13.9} & 0.399 & \textbf{0.081} \\
Sharpa W01~\cite{sharpa} & 14.9 & \textbf{10.4} & 0.418 & \textbf{0.058} \\
TouchScale glove~\cite{touchscale} & 29.2 & \textbf{13.1} & 0.423 & \textbf{0.095} \\
Wuji Glove (EgoExplorer)~\cite{egoexplorer,wujiglove} & 30.9 & \textbf{26.0} & 0.469 & \textbf{0.091} \\
Matrix CAD (HumanTouch)~\cite{spark0} & 16.6 & \textbf{12.4} & 0.396 & \textbf{0.121} \\
\bottomrule
\end{tabular}
\end{table}

\begin{figure*}[t]
\centering
\includegraphics[width=0.96\textwidth]{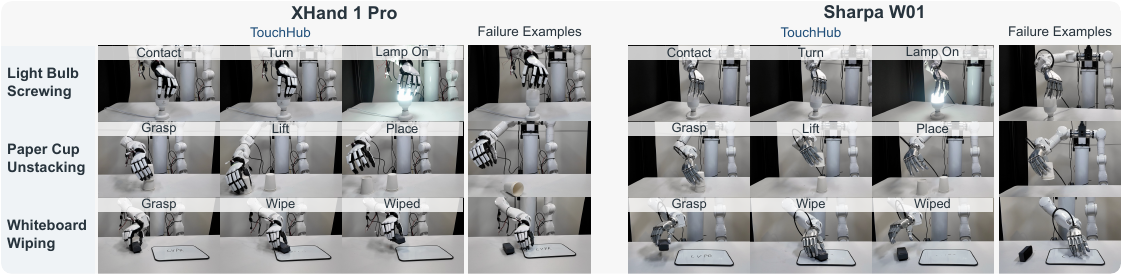}
\caption{\textbf{Light-bulb screwing, paper-cup unstacking, and whiteboard wiping on XHand 1 Pro and Sharpa W01.} For each hand and task, three frames show the TouchHub sequence, followed on the right by a failure example. \Cref{tab:policy} reports closed-loop success rates.}
\label{fig:robot}
\end{figure*}

\paragraph{Qualitative footprint analysis.}
In \cref{fig:rigqual}, \method{} recovers the two palm and three thumb-pad active taxels where raw transport lights seven and ten extra within-region taxels; on the thumb border, raw transport activates $23$ off-thumb taxels versus three for \method{} and one in the measured target ($>10\%$ of peak).

\subsection{Plug-and-Play Onboarding of Unseen Hardware and Datasets}
\label{sec:zeroshot}\label{sec:video}

\begin{figure}[tb]
\centering
\includegraphics[width=\linewidth]{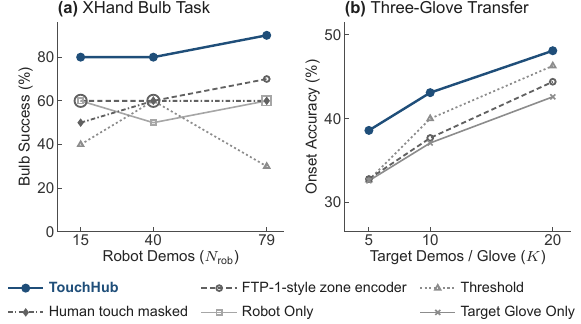}
\caption{\textbf{Robot and glove demonstration budgets.} (a)~XHand bulb-screwing success over 10 trials per point. Co-trained policies use 150 additional Juqiao demonstrations. (b)~Accuracy in identifying which finger first makes contact, averaged over three target gloves unseen by the pretrained HumanTouch reader as labeled demonstrations per glove increase.}
\label{fig:scaling}
\end{figure}

\paragraph{Generalization across sensor physics and coverage.}
With $f_\theta$ and $\omega_\phi$ frozen, vendor CAD layouts and unlabeled touch recordings onboard unseen skins without scripted calibration motions or gradient steps (\cref{tab:unseen}). Tested on held-out knitted Matrix after training only on film gloves (Juqiao and Crocket), \method{} achieves $0.729$ localization while cutting FA $9\times$ ($0.568\to 0.062$) and reading error $3\times$ ($2.10\to 0.69$). Evaluating co-training glove batches retargeted into capacitive XHand 1 Pro and optical Sharpa W01, alongside external TouchScale~\cite{touchscale}, EgoExplorer~\cite{egoexplorer}, and raw-CAD HumanTouch~\cite{spark0} recordings translated into the rig skins, \method{} reduces FA by $69\%$--$86\%$ and lowers source-to-target 3D centroid drift on every skin ($29.2\to 13.1\,$mm on TouchScale and $14.9\to 10.4\,$mm on Sharpa), while shared-region calibration prevents source palm load from saturating Sharpa's fingertip-only pads.

\paragraph{Connecting heterogeneous gloves to foundation tactile corpora.}
Synthesizing native taxels upstream lets non-Matrix gloves tap into foundation tactile datasets without fitting new tokenizers (\cref{fig:scaling}b). Adapting a contact-onset reader pretrained on $1{,}200$ HumanTouch~\cite{spark0} Matrix episodes to three gloves unseen by the reader---Juqiao, Crocket, and $96$-channel ModuTech (also unseen during \method{} pretraining)---outperforms single-glove training ($0.426$), thresholding, and an FTP-1-style zone encoder~\cite{ftp1} in the same reader backbone ($0.444$) across $K\in\{5,10,20\}$ labeled episodes, reaching $0.481$ at $K{=}20$. Whereas per-sensor encoders must learn a new input projection on each glove from scarce labels, \method{} maps each glove directly into the pretrained Matrix channel space even at $K{=}5$.

\begin{table*}[t]
\centering\footnotesize
\setlength{\tabcolsep}{2.4pt}
\caption{Closed-loop success rates (\%) with 95\% Wilson confidence intervals in brackets. Column counts give robot demonstrations. \emph{Human only} trains solely on human demonstrations. \emph{Human touch masked} co-trains on both sources with tactile inputs masked only for human demonstrations. For each task and hand, co-trained policies use the same human demonstrations ($132$/$131$ Crocket cup, $133$/$132$ Matrix whiteboard, and $150$ Juqiao bulb episodes on XHand/Sharpa).}
\label{tab:policy}
\begin{tabular}{@{}l c c ccc c c c@{}}
\toprule
Success rate (\%)\,$\uparrow$ & \multicolumn{5}{c}{\textbf{XHand 1 Pro}} & \multicolumn{3}{c}{\textbf{Sharpa W01}} \\
\cmidrule(lr){2-6}\cmidrule(l){7-9}
 & Paper cup & Whiteboard & \multicolumn{3}{c}{Light bulb} & Paper cup & Whiteboard & Light bulb \\
\cmidrule(lr){4-6}
Robot demos & 82 & 84 & 15 & 40 & 79 & 44 & 62 & 60 \\
\midrule
Robot only & 50\,{\scriptsize[30--70]} & 55\,{\scriptsize[34--74]} & 60\,{\scriptsize[31--83]} & 50\,{\scriptsize[24--76]} & 60\,{\scriptsize[31--83]} & 0\,{\scriptsize[0--11]} & \textbf{100}\,{\scriptsize[89--100]} & 40\,{\scriptsize[25--58]} \\
Human only & 35\,{\scriptsize[18--57]} & 25\,{\scriptsize[11--47]} & \multicolumn{3}{c}{30\,{\scriptsize[11--60]}} & 0\,{\scriptsize[0--11]} & 0\,{\scriptsize[0--11]} & 30\,{\scriptsize[17--48]} \\
Human touch masked & 55\,{\scriptsize[34--74]} & 55\,{\scriptsize[34--74]} & 50\,{\scriptsize[24--76]} & 60\,{\scriptsize[31--83]} & 60\,{\scriptsize[31--83]} & 60\,{\scriptsize[42--75]} & 87\,{\scriptsize[70--95]} & 50\,{\scriptsize[33--67]} \\
Touch thresholding & 35\,{\scriptsize[18--57]} & 40\,{\scriptsize[22--61]} & 40\,{\scriptsize[17--69]} & 60\,{\scriptsize[31--83]} & 30\,{\scriptsize[11--60]} & \textbf{100}\,{\scriptsize[89--100]} & 50\,{\scriptsize[33--67]} & 47\,{\scriptsize[30--64]} \\
FTP-1-style zone encoder~\cite{ftp1} & 60\,{\scriptsize[39--78]} & 60\,{\scriptsize[39--78]} & 60\,{\scriptsize[31--83]} & 60\,{\scriptsize[31--83]} & 70\,{\scriptsize[40--89]} & 57\,{\scriptsize[39--73]} & 80\,{\scriptsize[63--90]} & 47\,{\scriptsize[30--64]} \\
TouchHub & \textbf{100}\,{\scriptsize[84--100]} & \textbf{90}\,{\scriptsize[70--97]} & \textbf{80}\,{\scriptsize[49--94]} & \textbf{80}\,{\scriptsize[49--94]} & \textbf{90}\,{\scriptsize[60--98]} & 90\,{\scriptsize[74--97]} & 97\,{\scriptsize[83--99]} & \textbf{93}\,{\scriptsize[79--98]} \\
\bottomrule
\end{tabular}
\end{table*}

\subsection{Human-to-Robot Co-Training across Dexterous Hands}
\label{sec:policy}\label{sec:downstream}\label{sec:scaling}

\begin{table}[tb]
\centering\footnotesize
\setlength{\tabcolsep}{2.6pt}
\caption{Ablations across 12 transfer directions (three seeds). Synthetic layouts use Poisson-disk samples on MANO without data from other skins.}
\label{tab:ablation}
\begin{tabular}{@{}lccc@{}}
\toprule
Variant & \shortstack{10\,mm\\accuracy\,$\uparrow$} & \shortstack{False\\activation\,$\downarrow$} & \shortstack{Reading\\error\,$\downarrow$} \\
\midrule
Geometric transport only & \textbf{0.743} & 0.534 & 1.54 \\
Without footprint restoration & 0.733 & 0.444 & 1.37 \\
Without scale calibration & 0.731 & 0.235 & 0.68 \\
TouchHub (full) & 0.731 & 0.076 & 0.60 \\
\midrule
Restoration with unpaired gloves & 0.115 & 0.243 & 1.03 \\
Restoration with synthetic layouts & 0.729 & \textbf{0.075} & \textbf{0.58} \\
\bottomrule
\end{tabular}
\end{table}

\paragraph{Causal touch reliance and task-level analysis.}
We co-train one Diffusion Policy~\cite{diffusionpolicy} per task and hand across capacitive XHand 1 Pro ($143$ active taxels) and optical Sharpa W01 ($320$ pooled force-grid channels, $300$ active), pairing overhead RGB with calibrated 6-DoF wrist deltas and fingertip-IK joint targets (\cref{fig:robot,tab:policy}). Human data span three source gloves---palm-free Crocket ($132$/$131$ cup episodes on XHand/Sharpa), knitted Matrix ($133$/$132$ whiteboard episodes), and film Juqiao ($150$ bulb episodes)---all converted offline by the same frozen \method{} so every policy feeds human and robot touch through one shared, unmodified native-taxel encoder rather than per-sensor encoders. Across all six full-budget evaluations, \method{} reaches $90\%$--$100\%$ success and tops both \emph{Human touch masked} and the FTP-1-style zone encoder~\cite{ftp1} on every setting. Applying $40\%$ camera dropout bridges visual domain gaps and promotes tactile reliance: test-time frame shuffling raises XHand cup contact-action $L_1$ error by $+32.9\%$ under \method{}, versus $+8.8\%$ for thresholding and $+6.0\%$ for robot-only training.

Heuristic thresholding is brittle across tasks and embodiments (\cref{tab:policy}). On XHand, uncalibrated spillover and clipped light contacts drop thresholding below robot-only training on both paper-cup unstacking ($35\%$ vs.\ $50\%$) and whiteboard wiping ($40\%$ vs.\ $55\%$), whereas \method{} lifts closed-loop success to $100\%$ and $90\%$, respectively, surpassing \emph{Human touch masked} ($55\%$) and the zone encoder ($60\%$). On fingertip-only Sharpa W01, paper-cup success rises from $0\%$ with robot-only training to $60\%$ with \emph{Human touch masked}, and fingertip contact cues further raise both thresholding ($100\%$) and \method{} ($90\%$) well above the zone encoder ($57\%$). Once continuous contact regulation is required during Sharpa whiteboard wiping, however, thresholding degrades performance to $50\%$, whereas \method{} maintains $97\%$ success alongside the saturated robot-only policy ($100\%$).

\paragraph{Sub-finger gaiting and low-budget co-training.}
Seating and rotating a threaded bulb until illumination ($+150$ Juqiao demonstrations; \cref{fig:robot}, top) demands coordinated within-fingertip rolling under finger occlusion. On Sharpa W01, \emph{Human touch masked} ($50\%$), thresholding ($47\%$), and the zone encoder ($47\%$) remain near robot-only training ($40\%$), whereas \method{} preserves sub-finger contact trajectories to reach $93\%$ success. Across XHand demonstration budgets of $15$, $40$, and $79$ robot episodes (\cref{fig:scaling}a), co-training with \method{} reaches $80\%$, $80\%$, and $90\%$ success, matching or exceeding full-budget baselines with only $15$ robot demonstrations and consistently outperforming robot-only training ($50\%$--$60\%$), \emph{Human touch masked} ($50\%$--$60\%$), thresholding ($30\%$--$60\%$), and the zone encoder ($60\%$--$70\%$).

\subsection{Core Mechanism Ablations}
\label{sec:ablation}

\Cref{tab:ablation} tests three design choices. First, $\hat{\mathbf{x}}_b = W I_b \hat{\mathbf{s}}_b$ couples intensity with support: relative to raw transport ($0.534$ FA, $1.54$ error), scale calibration alone (\emph{w/o $f_\theta$}) leaves spillover ($0.444$ FA, $1.37$ error) and footprint sharpening alone (\emph{w/o $\omega_\phi$}) leaves unscaled tails above $\eta_b$ ($0.235$ FA, $0.68$ error), whereas combining both cuts FA $7\times$ to $0.076$ ($0.60$ error; $4$-step Euler halves $1$-step FA $0.151$). Second, cross-sensor $f_\theta$ collapses localization to $0.115$ ($0.225$ under $<10\,$mm OT), whereas synthetic MANO Poisson-disk layouts $d'$ ($0$ other skins) match multi-glove pretraining ($0.729$ localization, $0.075$ FA, $0.58$ error). Third, with only $20$ unlabeled contact windows, $\omega_\phi$ ($0.67$ error; $0.60$ full) tops $1001$-knot quantiles ($1.12$), linear log-scaling ($0.75$), and skew-normal CDF matching ($0.75$; $|\gamma_d|{<}0.28$ exceeded on Juqiao/Crocket).

\subsection{Limitations}
\label{sec:limitations}
Rest-pose MANO registration does not model glove sleeve slip under deep finger flexion or sub-finger contact-point shifts from link-length and fingertip-curvature differences between human hands and robot hands under fingertip IK. Regions uninstrumented on a source glove (such as the palm on Crocket) remain at target resting baseline $\rho_b$ rather than hallucinating contacts. Finally, unlabeled quantile calibration aligns responses up to corpus grasp-load distributions rather than absolute Newton force, and extending scalar normal-touch retargeting to three-axis shear will require tangent-space vector transport on MANO.

\section{Conclusion}
\label{sec:concl}
We presented TouchHub, which extends plug-and-play 3D retargeting from hand kinematics to touch by translating human glove recordings directly into native robot taxels without paired contacts or retraining. Projecting 3D layouts onto a shared MANO surface localizes contacts geometrically, decoupling the remaining cross-sensor gap into self-supervised within-sensor footprint restoration and monotone response scale calibration. Using only vendor layouts and unlabeled touch recordings without scripted calibration motions, frozen TouchHub onboards unseen sensor families, dexterous hands, and public glove corpora, turning off-the-shelf human demonstrations into effective closed-loop manipulation data across heterogeneous robot hands.

{
    \small
    \renewcommand{\bibfont}{\fontsize{9pt}{10.75pt}\selectfont}
    \bibliographystyle{ieeenat\string_fullname}
    \bibliography{main}

\begin{thebibliography}{51}
\providecommand{\natexlab}[1]{#1}
\providecommand{\url}[1]{\texttt{#1}}
\expandafter\ifx\csname urlstyle\endcsname\relax
  \providecommand{\doi}[1]{doi: #1}\else
  \providecommand{\doi}{doi: \begingroup \urlstyle{rm}\Url}\fi

\bibitem[Bi et~al.(2026)Bi, Wang, Reddy, Lin, Khajikhanov, Gao, and Soh]{htt}
Jianxin Bi, Qiang Wang, Jayaram Reddy, Kelvin Lin, Soibkhon Khajikhanov, Ruihan
  Gao, and Harold Soh.
\newblock Heterogeneous tactile transformer.
\newblock In \emph{CoRL}, 2026.

\bibitem[Cao et~al.(2026)Cao, Hong, Yang, Choi, Fei-Fei, Wu, and Huang]{fact}
Zhi Cao, Yining Hong, Jiaolong Yang, Yejin Choi, Li Fei-Fei, Jiajun Wu, and
  Huang Huang.
\newblock {FACT}: A multimodal force-action-track foundation model for
  human-to-robot dexterity.
\newblock \emph{arXiv preprint arXiv:2610.19155}, 2026.

\bibitem[Cha et~al.(2026)Cha, Kim, Kwon, and Hong]{flowbind}
Yeonwoo Cha, Semin Kim, Jinhyeon Kwon, and Seunghoon Hong.
\newblock {FlowBind}: Efficient any-to-any generation with bidirectional flows.
\newblock In \emph{ICLR}, 2026.
\newblock arXiv:2512.15420.

\bibitem[Chen et~al.(2026{\natexlab{a}})Chen, Hu, Ma, Yue, Yu, Chen, Lai, Pan,
  Yang, Sun, Cui, Jiang, Liu, and Chen]{tacross}
Bo Chen, Huanzhang Hu, Junyang Ma, Bo Yue, Fangdi Yu, Haijier Chen, Xianxin
  Lai, Shuyu Pan, Zhen Yang, Xiaoquan Sun, Wenze Cui, Zhongliang Jiang,
  Shaopeng Liu, and Jiayu Chen.
\newblock {TACROSS}: An efficient and low-cost scalable human touch system
  across heterogeneous tactile sensors for dexterous robot learning.
\newblock \emph{arXiv preprint arXiv:2610.11945}, 2026{\natexlab{a}}.

\bibitem[Chen et~al.(2026{\natexlab{b}})Chen, Lin, Lyu, Xiang, Tang, Nian, Cai,
  Ye, Yu, Zhu, Chen, Qin, Chen, Wu, Gong, Lei, Zhang, Su, Liang, Xu, Luo, and
  Ding]{spark0}
Tianxing Chen, Wenwei Lin, Chuqiao Lyu, Peicheng Xiang, Junyuan Tang, Tian
  Nian, Zijian Cai, Kehe Ye, Chenze Yu, Wenxuan Zhu, Eric~J. Chen, Yan Qin, Yue
  Chen, Tongyu Wu, Junhao Gong, Kai-Chong Lei, Jiahao Zhang, Kailun Su, Qiwei
  Liang, Renjing Xu, Ping Luo, and Wenbo Ding.
\newblock {Spark-0}: Scaling spatially aligned tactile pretraining for robot
  dexterous manipulation.
\newblock \emph{arXiv preprint
  \href{https://arxiv.org/pdf/2610.22342}{arXiv:2610.22342}},
  2026{\natexlab{b}}.

\bibitem[Chi et~al.(2023)Chi, Feng, Du, Xu, Cousineau, Burchfiel, and
  Song]{diffusionpolicy}
Cheng Chi, Siyuan Feng, Yilun Du, Zhenjia Xu, Eric Cousineau, Benjamin
  Burchfiel, and Shuran Song.
\newblock Diffusion policy: Visuomotor policy learning via action diffusion.
\newblock In \emph{Robotics: Science and Systems (RSS)}, 2023.

\bibitem[Daras et~al.(2023)Daras, Shah, Dagan, Gollakota, Dimakis, and
  Klivans]{ambientdiffusion}
Giannis Daras, Kulin Shah, Yuval Dagan, Aravind Gollakota, Alexandros~G.
  Dimakis, and Adam Klivans.
\newblock Ambient diffusion: Learning clean distributions from corrupted data.
\newblock In \emph{Advances in Neural Information Processing Systems}, 2023.

\bibitem[Delbracio and Milanfar(2023)]{indi}
Mauricio Delbracio and Peyman Milanfar.
\newblock Inversion by direct iteration: An alternative to denoising diffusion
  for image restoration.
\newblock \emph{Transactions on Machine Learning Research}, 2023.
\newblock arXiv:2303.11435.

\bibitem[Feng et~al.(2025)Feng, Hu, Xia, Gao, Shen, Sun, Fang, and
  Hu]{anytouch}
Ruoxuan Feng, Jiangyu Hu, Wenke Xia, Tianci Gao, Ao Shen, Yuhao Sun, Bin Fang,
  and Di Hu.
\newblock {AnyTouch}: Learning unified static-dynamic representation across
  multiple visuo-tactile sensors.
\newblock In \emph{ICLR}, 2025.

\bibitem[Flamary et~al.(2021)Flamary, Courty, Gramfort, Alaya, Boisbunon,
  Chambon, Chapel, Corenflos, Fatras, Fournier, Gautheron, Gayraud, Janati,
  Rakotomamonjy, Redko, Rolet, Schutz, Seguy, Sutherland, Tavenard, Tong, and
  Vayer]{pot}
R{\'e}mi Flamary, Nicolas Courty, Alexandre Gramfort, Mokhtar~Z. Alaya,
  Aur{\'e}lie Boisbunon, Stanislas Chambon, Laetitia Chapel, Adrien Corenflos,
  Kilian Fatras, Nemo Fournier, L{\'e}o Gautheron, Nathalie T.~H. Gayraud,
  Hicham Janati, Alain Rakotomamonjy, Ievgen Redko, Antoine Rolet, Antony
  Schutz, Vivien Seguy, Danica~J. Sutherland, Romain Tavenard, Alexander Tong,
  and Titouan Vayer.
\newblock {POT}: {Python} optimal transport.
\newblock \emph{Journal of Machine Learning Research}, 22\penalty0
  (78):\penalty0 1--8, 2021.

\bibitem[Han et~al.(2026)Han, Peng, Dong, Hu, Jia, Wang, Zheng, Zhang, Zeng,
  Zhang, Song, Zou, Dong, Guan, Cheng, Zhu, Shen, Xue, and Ning]{lingbottouch}
Bing Han, Yichuan Peng, Haoyu Dong, Yuanmeng Hu, Yongyi Jia, Fangjing Wang,
  Kecheng Zheng, Yiming Zhang, Yanhong Zeng, Xiaoqing Zhang, Chen Song, Rundong
  Zou, Anqi Dong, Yuan Guan, Ka~Leong Cheng, Xing Zhu, Yujun Shen, Nan Xue, and
  Wei Ning.
\newblock Learning heterogeneous tactile representation for general dexterous
  manipulation.
\newblock \emph{arXiv preprint arXiv:2611.12806}, 2026.

\bibitem[Hertrich et~al.(2025)Hertrich, Chambolle, and Delon]{hertrich2025}
Johannes Hertrich, Antonin Chambolle, and Julie Delon.
\newblock On the relation between rectified flows and optimal transport.
\newblock In \emph{Advances in Neural Information Processing Systems}, 2025.
\newblock arXiv:2505.19712.

\bibitem[Higuera et~al.(2025)Higuera, Sharma, Bodduluri, Fan, Lancaster,
  Kalakrishnan, Kaess, Boots, Lambeta, Wu, and Mukadam]{sparsh}
Carolina Higuera, Akash Sharma, Chaithanya~Krishna Bodduluri, Taosha Fan,
  Patrick Lancaster, Mrinal Kalakrishnan, Michael Kaess, Byron Boots, Mike
  Lambeta, Tingfan Wu, and Mustafa Mukadam.
\newblock Sparsh: Self-supervised touch representations for vision-based
  tactile sensing.
\newblock In \emph{Conference on Robot Learning (CoRL)}, pages 885--915, 2025.

\bibitem[Jeon et~al.(2026)Jeon, Kim, and Joo]{hope}
Subin Jeon, Byungjun Kim, and Hanbyul Joo.
\newblock {HOPE}: Hand-object pressure estimation from monocular videos.
\newblock In \emph{Advances in Neural Information Processing Systems
  (NeurIPS)}, 2026.

\bibitem[Kim et~al.(2024)Kim, Kwon, Kim, and Ye]{unsb}
Beomsu Kim, Gihyun Kwon, Kwanyoung Kim, and Jong~Chul Ye.
\newblock Unpaired image-to-image translation via neural {S}chr{\"o}dinger
  bridge.
\newblock In \emph{ICLR}, 2024.

\bibitem[Li et~al.(2026{\natexlab{a}})Li, Yuan, Zhang, Huang, Xu, Chen, Wang,
  Li, and Tang]{touchannotator}
Ao Li, Zhihao Yuan, Chubin Zhang, Kunrui Huang, Sheng Xu, Zengjue Chen, Junjie
  Wang, Jiawei Li, and Yansong Tang.
\newblock {TouchAnnotator}: Multi-source tactile supervision with
  privileged-view distillation.
\newblock \emph{arXiv preprint arXiv:2611.09129}, 2026{\natexlab{a}}.

\bibitem[Li et~al.(2026{\natexlab{b}})Li, Wang, Yang, Zhu, Fang, Zeng, Han,
  Wang, Wang, Huang, Wang, Shimada, Luo, Li, Lv, Mukadam, Ranjan, Zhang, He,
  Liu, Chen, Pavone, Liu, Li, Tomizuka, and Fan]{touchscale}
Dayou Li, Hao Wang, Qianqian Yang, Zihao Zhu, Haoquan Fang, Ziyao Zeng, Yan
  Han, Zihan Wang, Yan Wang, Baoru Huang, Dilin Wang, Kenji Shimada, Yiyue Luo,
  Manling Li, Teresa Lv, Mustafa Mukadam, Rakesh Ranjan, Ruohan Zhang, Qi He,
  Changliu Liu, Xu Chen, Marco Pavone, Bangya Liu, Jiachen Li, Masayoshi
  Tomizuka, and Zhiwen Fan.
\newblock {TouchScale}: 500 hours of human vision and touch for visual-tactile
  learning.
\newblock \emph{arXiv preprint arXiv:2610.10288}, 2026{\natexlab{b}}.

\bibitem[Li et~al.(2018)Li, Wang, Shi, Hou, and Liu]{adabn}
Yanghao Li, Naiyan Wang, Jianping Shi, Xiaodi Hou, and Jiaying Liu.
\newblock Adaptive batch normalization for practical domain adaptation.
\newblock \emph{Pattern Recognition}, 80:\penalty0 109--117, 2018.

\bibitem[Liu et~al.(2023)Liu, Gong, and Liu]{rectifiedflow}
Xingchao Liu, Chengyue Gong, and Qiang Liu.
\newblock Flow straight and fast: Learning to generate and transfer data with
  rectified flow.
\newblock In \emph{ICLR}, 2023.

\bibitem[M{\'e}moli(2011)]{memoli2011}
Facundo M{\'e}moli.
\newblock {Gromov--Wasserstein} distances and the metric approach to object
  matching.
\newblock \emph{Foundations of Computational Mathematics}, 11\penalty0
  (4):\penalty0 417--487, 2011.

\bibitem[Park et~al.(2026)Park, Bhadang, Sferrazza, Yi, and Wang]{tactx}
Junsung Park, Sachin Bhadang, Carmelo Sferrazza, Sha Yi, and Xiaolong Wang.
\newblock {TactX}: Learning shared tactile representations across diverse
  sensors.
\newblock In \emph{CoRL}, 2026.

\bibitem[Park et~al.(2020)Park, Efros, Zhang, and Zhu]{cut}
Taesung Park, Alexei~A. Efros, Richard Zhang, and Jun-Yan Zhu.
\newblock Contrastive learning for unpaired image-to-image translation.
\newblock In \emph{ECCV}, 2020.

\bibitem[Peyr\'e and Cuturi(2019)]{peyre2019}
Gabriel Peyr\'e and Marco Cuturi.
\newblock Computational optimal transport.
\newblock \emph{Foundations and Trends in Machine Learning}, 11\penalty0
  (5--6):\penalty0 355--607, 2019.

\bibitem[Poffet et~al.(2026)Poffet, Strong, Dhawan, Shi, Neelaveni, Yuan, Bao,
  and {Kennedy III}]{vistacalign}
Julien Poffet, Matthew Strong, Ankush Dhawan, Baiyu Shi, Shalika Neelaveni,
  Yujia Yuan, Zhenan Bao, and Monroe {Kennedy III}.
\newblock {VisTacAlign}: Co-training dexterous policies on tactile human and
  robot demonstrations using visual-tactile alignment.
\newblock \emph{arXiv preprint arXiv:2609.30959}, 2026.

\bibitem[{ROBOTERA}(2026)]{xhand}
{ROBOTERA}.
\newblock {XHAND 1 Pro} tactile sensor module technical manual.
\newblock ROBOTERA Technical Documentation, 2026.
\newblock Capacitive field-effect fingertip, phalanx, and palm sensor
  specification.

\bibitem[Rodriguez et~al.(2025)Rodriguez, Dou, Oller, Owens, and
  Fazeli]{crosssensortouch}
Samanta Rodriguez, Yiming Dou, Miquel Oller, Andrew Owens, and Nima Fazeli.
\newblock Cross-sensor touch generation.
\newblock In \emph{CoRL}, pages 152--167, 2025.

\bibitem[Romero et~al.(2017)Romero, Tzionas, and Black]{mano}
Javier Romero, Dimitrios Tzionas, and Michael~J. Black.
\newblock Embodied hands: Modeling and capturing hands and bodies together.
\newblock \emph{ACM Transactions on Graphics}, 36\penalty0 (6):\penalty0
  245:1--245:17, 2017.

\bibitem[Sharma et~al.(2025)Sharma, Higuera, Bodduluri, Liu, Fan, Hellebrekers,
  Lambeta, Boots, Kaess, Wu, Hogan, and Mukadam]{sparshskin}
Akash Sharma, Carolina Higuera, Chaithanya~Krishna Bodduluri, Zixi Liu, Taosha
  Fan, Tess Hellebrekers, Mike Lambeta, Byron Boots, Michael Kaess, Tingfan Wu,
  Francois~Robert Hogan, and Mustafa Mukadam.
\newblock Self-supervised perception for tactile skin covered dexterous hands.
\newblock In \emph{Conference on Robot Learning (CoRL)}, pages 2311--2328,
  2025.

\bibitem[{Sharpa}(2026)]{sharpa}
{Sharpa}.
\newblock {Sharpa W01} dexterous hand.
\newblock \url{https://www.sharpa.com/pages/w01}, 2026.
\newblock Product page, accessed November 15, 2026.

\bibitem[Shocher et~al.(2018)Shocher, Cohen, and Irani]{zssr}
Assaf Shocher, Nadav Cohen, and Michal Irani.
\newblock ``{Zero-Shot}'' super-resolution using deep internal learning.
\newblock In \emph{IEEE/CVF Conference on Computer Vision and Pattern
  Recognition (CVPR)}, pages 3118--3126, 2018.

\bibitem[Shrestha and Fu(2024)]{dimension}
Sagar Shrestha and Xiao Fu.
\newblock Towards identifiable unsupervised domain translation: A diversified
  distribution matching approach.
\newblock In \emph{International Conference on Learning Representations
  (ICLR)}, 2024.

\bibitem[Shrestha and Fu(2025)]{dfm}
Sagar Shrestha and Xiao Fu.
\newblock Diversified flow matching with translation identifiability.
\newblock In \emph{International Conference on Machine Learning (ICML)}, pages
  55360--55378, 2025.

\bibitem[Slepyan et~al.(2026)Slepyan, Bethala, Gu, Dangle, Zhou, Fu, Sim, Basu,
  Yin, Karim, Hager, Bharadhwaj, Bhattad, Jatavallabhula, and Thakor]{opentac}
Ariel Slepyan, Geeta Chandra~Raju Bethala, Jiafeng Gu, Anagha~Rajendra Dangle,
  Yinzhe Zhou, Hongyuan Fu, Jade Sim, Tuhin Basu, Xinyi Yin, Md~Faizal Karim,
  Gregory Hager, Homanga Bharadhwaj, Anand Bhattad, Krishna~Murthy
  Jatavallabhula, and Nitish~V. Thakor.
\newblock {OpenTac}: An open ecosystem for customizable, scalable, and
  transferable {3D} tactile sensing.
\newblock \emph{arXiv preprint arXiv:2610.31661}, 2026.

\bibitem[Song et~al.(2025)Song, Li, Fu, Murphy, Zhou, Shiv, Li, Xiong, Owens,
  Du, Luo, Cheng, Torralba, Matusik, and Liang]{opentouch}
Yuxin~Ray Song, Jinzhou Li, Rao Fu, Devin Murphy, Kaichen Zhou, Rishi Shiv,
  Yaqi Li, Haoyu Xiong, Crystal~Elaine Owens, Yilun Du, Yiyue Luo, Xianyi
  Cheng, Antonio Torralba, Wojciech Matusik, and Paul~Pu Liang.
\newblock {OpenTouch}: Bringing full-hand touch to real-world interaction.
\newblock \emph{arXiv preprint arXiv:2512.16842}, 2025.

\bibitem[Tong et~al.(2024)Tong, Fatras, Malkin, Huguet, Zhang, Rector-Brooks,
  Wolf, and Bengio]{otcfm}
Alexander Tong, Kilian Fatras, Nikolay Malkin, Guillaume Huguet, Yanlei Zhang,
  Jarrid Rector-Brooks, Guy Wolf, and Yoshua Bengio.
\newblock Improving and generalizing flow-based generative models with
  minibatch optimal transport.
\newblock \emph{Transactions on Machine Learning Research}, 2024.

\bibitem[Wi et~al.(2026)Wi, Yin, Xiang, Sharma, Malik, Mukadam, Fazeli, and
  Hellebrekers]{tactalign}
Youngsun Wi, Jessica Yin, Elvis Xiang, Akash Sharma, Jitendra Malik, Mustafa
  Mukadam, Nima Fazeli, and Tess Hellebrekers.
\newblock {TactAlign}: Human-to-robot policy transfer via tactile alignment.
\newblock In \emph{RSS}, 2026.

\bibitem[{Wuji Tech}(2026)]{wujiglove}
{Wuji Tech}.
\newblock {Wuji Glove} {SDK} tactile data reference.
\newblock
  \url{https://docs.wuji.tech/docs/en/wuji-glove/latest/sdk-data-reference/tactile},
  2026.
\newblock Accessed November 2026.

\bibitem[Xu et~al.(2025)Xu, Zhang, Hou, Xu, Fan, Veloso, and Song]{dexumi}
Mengda Xu, Han Zhang, Yifan Hou, Zhenjia Xu, Linxi Fan, Manuela Veloso, and
  Shuran Song.
\newblock {DexUMI}: Using human hand as the universal manipulation interface
  for dexterous manipulation.
\newblock In \emph{Conference on Robot Learning (CoRL)}, pages 437--459, 2025.

\bibitem[Yang et~al.(2024)Yang, Feng, Chen, Park, Wang, Dou, Zeng, Chen,
  Gangopadhyay, Owens, and Wong]{unitouch}
Fengyu Yang, Chao Feng, Ziyang Chen, Hyoungseob Park, Daniel Wang, Yiming Dou,
  Ziyao Zeng, Xien Chen, Rit Gangopadhyay, Andrew Owens, and Alex Wong.
\newblock Binding touch to everything: Learning unified multimodal tactile
  representations.
\newblock In \emph{CVPR}, pages 26340--26353, 2024.

\bibitem[Yang et~al.(2026)Yang, Shi, Yu, Liu, Longhini, Wang, Antonova, Bao,
  and Bohg]{sota}
Jingyun Yang, Baiyu Shi, Timothy Yu, Haitian Liu, Alberta Longhini, Weichen
  Wang, Rika Antonova, Zhenan Bao, and Jeannette Bohg.
\newblock {SoTa}: Soft tactile skins for dexterous manipulation.
\newblock \emph{arXiv preprint arXiv:2610.02338}, 2026.

\bibitem[Yin et~al.(2026)Yin, Qi, Wi, Kundu, Lambeta, Yang, Wang, Wu, Malik,
  and Hellebrekers]{osmo}
Jessica Yin, Haozhi Qi, Youngsun Wi, Sayantan Kundu, Mike Lambeta, William
  Yang, Changhao Wang, Tingfan Wu, Jitendra Malik, and Tess Hellebrekers.
\newblock {OSMO}: Open-source tactile glove for human-to-robot skill transfer.
\newblock \emph{IEEE Robotics and Automation Letters}, 11\penalty0
  (7):\penalty0 8347--8354, 2026.

\bibitem[Yuan et~al.(2026)Yuan, Zhang, Zhou, Chen, Wang, Liu, Niu, Wang, Zhang,
  Zhang, Hu, Gong, Xing, Wen, Lu, Zhang, and Gao]{ftp1}
Chengbo Yuan, Zicheng Zhang, Mingjie Zhou, Wendi Chen, Yi Wang, Zhuoyang Liu,
  Dantong Niu, Shuo Wang, Hui Zhang, Wenkang Zhang, Yingdong Hu, Yuanqing Gong,
  Wanli Xing, Chuan Wen, Cewu Lu, Kaifeng Zhang, and Yang Gao.
\newblock {FTP-1}: A generalist foundation tactile policy across tactile
  sensors for contact-rich manipulation.
\newblock In \emph{CoRL}, 2026.

\bibitem[Zhang et~al.(2025)Zhang, Cai, Yuan, Xu, and Lu]{unitachand}
Chi Zhang, Penglin Cai, Haoqi Yuan, Chaoyi Xu, and Zongqing Lu.
\newblock {UniTacHand}: Unified spatio-tactile representation for human to
  robotic hand skill transfer.
\newblock \emph{arXiv preprint arXiv:2512.21233}, 2025.

\bibitem[Zhang et~al.(2026{\natexlab{a}})Zhang, Cai, Xi, Yuan, Luo, Zhang,
  Zheng, Xu, and Lu]{ttp}
Chi Zhang, Penglin Cai, Ziheng Xi, Haoqi Yuan, Hao Luo, Wanpeng Zhang, Sipeng
  Zheng, Chaoyi Xu, and Zongqing Lu.
\newblock Human-centric transferable tactile pre-training for dexterous robotic
  manipulation.
\newblock \emph{arXiv preprint arXiv:2607.01067}, 2026{\natexlab{a}}.

\bibitem[Zhang et~al.(2026{\natexlab{b}})Zhang, Zhang, Zou, Chen, Wu, Hu,
  Zhang, Hu, Yuan, and Xu]{touchbridge}
Haozhe Zhang, Gu Zhang, Zirui Zou, Yuzheng Chen, Jinlong Wu, Zixuan Hu, Jianke
  Zhang, Yucheng Hu, Zhecheng Yuan, and Huazhe Xu.
\newblock {TouchBridge}: Tactile-conditioned human-to-robot transfer for
  dexterous manipulation.
\newblock \emph{arXiv preprint arXiv:2610.40349}, 2026{\natexlab{b}}.

\bibitem[Zhang et~al.(2026{\natexlab{c}})Zhang, Yuan, Zhang, Cheng, and
  Gao]{egotac}
Wenkang Zhang, Chengbo Yuan, Zicheng Zhang, Zhengxue Cheng, and Yang Gao.
\newblock {EgoTac}: In-the-wild tactile prediction from egocentric vision.
\newblock In \emph{Advances in Neural Information Processing Systems
  (NeurIPS)}, 2026{\natexlab{c}}.

\bibitem[Zhang et~al.(2026{\natexlab{d}})Zhang, Liu, Tang, Wang, Wang, Cheng,
  Lin, Wen, Li, Zhan, and Liu]{medex}
Xuancheng Zhang, Xuetao Liu, Qianying Tang, Jizhe Wang, Runsheng Wang, Zhijing
  Cheng, Bochen Lin, Haoran Wen, Ming Li, Kun Zhan, and Yu Liu.
\newblock {ME-Dex} 1.0: Bringing heterogeneous tactile sensing into world
  action modeling.
\newblock \emph{arXiv preprint arXiv:2609.21449}, 2026{\natexlab{d}}.

\bibitem[Zhao et~al.(2025{\natexlab{a}})Zhao, Ma, Wang, and Adelson]{t3}
Jialiang Zhao, Yuxiang Ma, Lirui Wang, and Edward Adelson.
\newblock Transferable tactile transformers for representation learning across
  diverse sensors and tasks.
\newblock In \emph{Conference on Robot Learning (CoRL)}, pages 3766--3779,
  2025{\natexlab{a}}.

\bibitem[Zhao et~al.(2025{\natexlab{b}})Zhao, Kwon, Streli, Pollefeys, and
  Holz]{egopressure}
Yiming Zhao, Taein Kwon, Paul Streli, Marc Pollefeys, and Christian Holz.
\newblock {EgoPressure}: A dataset for hand pressure and pose estimation in
  egocentric vision.
\newblock In \emph{IEEE/CVF Conference on Computer Vision and Pattern
  Recognition (CVPR)}, pages 27727--27738, 2025{\natexlab{b}}.

\bibitem[Zhou et~al.(2026)Zhou, Jiang, Shen, Liu, Shi, Liu, Li, Yang, Cao,
  Zhou, Wang, Mu, Shen, and Zhang]{egoexplorer}
Yunsong Zhou, Xuekun Jiang, Haiqi Shen, Hangxu Liu, Chaojian Shi, Yujie Liu,
  Jingyuan Li, Haoran Yang, Jiafei Cao, Dongzhan Zhou, Dong Wang, Yao Mu,
  Chunhua Shen, and Weinan Zhang.
\newblock {EgoExplorer}: A vision-motion-touch observatory for human
  loco-manipulation in situ.
\newblock \emph{arXiv preprint arXiv:2610.18872}, 2026.

\bibitem[Zhu et~al.(2017)Zhu, Park, Isola, and Efros]{cyclegan}
Jun-Yan Zhu, Taesung Park, Phillip Isola, and Alexei~A. Efros.
\newblock Unpaired image-to-image translation using cycle-consistent
  adversarial networks.
\newblock In \emph{IEEE International Conference on Computer Vision (ICCV)},
  pages 2223--2232, 2017.

\end{thebibliography}
}

\ifwithsuppl
\clearpage
\maketitlesupplementary
\appendix
% Supplementary Material: synchronized with main paper (\maketitlesupplementary in main.tex).
\suppressfloats[t]

% ------------------------------------------------------------------------------------------------
\section{Evaluated Hardware, Leave-One-Out Onboarding, and External Baselines}
\label{sec:supptables}\label{sec:suppbaselines}

All $10$ tactile gloves, dexterous robot hands, and external public glove benchmarks evaluated in our study are listed in \cref{tab:devices}, spanning $2{,}327$ in-house human-glove episodes (${\sim}3.8\,$h) and $1{,}090$ robot-hand episodes ($679$ on Wuji~2, ${\sim}5.5\,$h, plus $411$ policy demonstrations on XHand 1 Pro and Sharpa W01) alongside three public external corpora: the public HumanTouch (Spark-0) release~\cite{spark0} ($17{,}609$ Matrix glove episode files across $10$ tasks, ${\sim}133\,$h; we sample $400$ episodes for zero-retraining onboarding in \cref{tab:unseen} and $1{,}200$ episodes to pretrain the contact-onset reader in \cref{fig:scaling}b), TouchScale~\cite{touchscale} ($500\,$h collected in the paper, $100\,$h public release, evaluated here on an $8$-shard ${\sim}2\,$h split of $6$ statistics and $2$ test shards registered to MANO from official patch metadata), and EgoExplorer~\cite{egoexplorer,wujiglove} ($100\,$h multi-rig corpus, evaluated here on the $18$-episode, $66\,$min per-taxel resistive Wuji Glove snapshot \texttt{aaa996be28} with $12$ statistics and $6$ test episodes). These platforms span resistive knitted textiles, resistive printed films, capacitive multi-zone skins, distributed glove arrays, and optical visuotactile fingertip pads across whole-hand and fingertip-only layouts. All in-house human-glove episodes were recorded with informed consent by adult operators wearing commercial non-invasive tactile gloves during tabletop manipulation, containing no personally identifiable information, so no separate IRB review was required under institutional guidelines.

\begin{table}[h]
\centering\footnotesize
\setlength{\tabcolsep}{1.0pt}
\caption{Evaluated rig skins, unseen devices, and public glove datasets. Taxel counts are per right hand.}
\label{tab:devices}
\begin{tabular*}{\linewidth}{@{\extracolsep{\fill}}lllrcc@{}}
\toprule
Sensor / corpus & Role & Modality & Taxels & Palm & Scale \\
\midrule
Matrix knit & human & Resistive knit & 460 & Yes & 444 ep.\ (77\,min) \\
Wuji 2 (Matrix) & robot & Resistive knit & 320 & Yes & 679 ep.\ (332\,min) \\
Juqiao & human & Resistive film & 256 & Yes & 587 ep.\ (54\,min) \\
Crocket & human & Resistive film & 300 & No & 714 ep.\ (47\,min) \\
\midrule
ModuTech & human & Resistive film & 96 & Yes & 582 ep.\ (47\,min) \\
XHand 1 Pro~\cite{xhand} & robot & Capacitive & 143 & Yes & 245 ep. \\
Sharpa W01~\cite{sharpa} & robot & Optical & 300 & No & 166 ep. \\
\midrule
TouchScale~\cite{touchscale} & public & Distributed & 880 & Yes & \shortstack{$100\,$h\\(${\sim}2\,$h eval.)} \\
EgoExplorer~\cite{egoexplorer,wujiglove} & public & Resistive & 526 & Yes & \shortstack{$100\,$h\\($66\,$min eval.)} \\
HumanTouch~\cite{spark0} & public & Resistive knit & 460 & Yes & \shortstack{$\sim$133\,h\\(17{,}609 ep.)} \\
\bottomrule
\end{tabular*}\\[2pt]
\parbox{\linewidth}{\scriptsize Wuji 2 carries a commercial Matrix skin. XHand retains $143$ active channels out of $165$ capacitive slots~\cite{xhand}. Sharpa policy inputs pool each fingertip's $60{\times}60{\times}3$ SDK force-field norm into an $8{\times}8$ grid ($300$ active cells out of $320$ channels, masking $20$ uninstrumented corners)~\cite{sharpa}. TouchScale~\cite{touchscale} ($500\,$h paper, $100\,$h public release) is evaluated on $8$ shards (${\sim}2\,$h; $6$ stats, $2$ test); EgoExplorer~\cite{egoexplorer,wujiglove} ($100\,$h total) is evaluated on its $18$-episode ($66\,$min) per-taxel Wuji Glove subset ($24{\times}31$ matrix, unified to $526$ active right-hand taxels); HumanTouch~\cite{spark0} ($360$ carded channels out of $460$ slots) uses $400$ episodes for \cref{tab:unseen} and $1{,}200$ for \cref{fig:scaling}b. Robot episode counts appear in \cref{tab:policyproto}.}
\end{table}

\begin{figure}[h]
\centering
\includegraphics[width=0.88\linewidth]{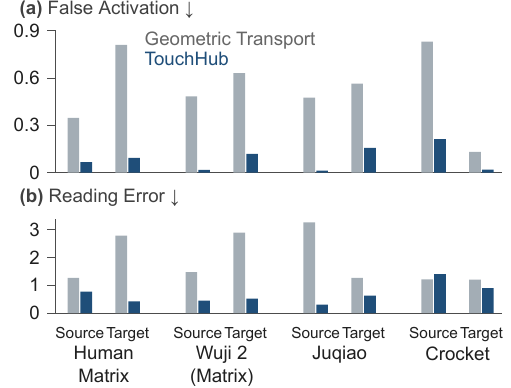}
\caption{\textbf{Leave-one-glove-out transfer without retraining.} Each held-out skin serves as source or target. Panels show (a)~false activation on untouched fingers and (b)~log-reading error. Each bar in (b) summarizes three transfer directions by their median (three seeds).}
\label{fig:perdevice}
\end{figure}

\paragraph{Per-glove leave-one-out analysis.}
\Cref{fig:perdevice} breaks down zero-retraining onboarding by individual rig skin when each held-out skin acts either as source or as target. With $f_\theta$ and $\omega_\phi$ frozen, \method{} suppresses untouched-finger false activation below zero-weight geometric transport across every source and target role, cutting false activation from $0.811$ to $0.093$ on Matrix as target, $0.831$ to $0.212$ on palm-free Crocket as source, and $0.475$ to $0.012$ on Juqiao as source. Averaged across the eight source and target role bars (each the $3$-direction median for that role), log-reading error drops from $1.92$ to $0.67$ ($1.54$ to $0.67$ under the $12$-direction median in \cref{tab:unseen}), including $3.26$ to $0.30$ on Juqiao as source and $2.89$ to $0.52$ on Wuji~2 as target.

\begin{table}[h]
\centering\footnotesize
\setlength{\tabcolsep}{1.5pt}
\caption{Cross-sensor retargeting on the held-out rig test split (12 directions unless noted, three seeds; baseline rows report our taxel-space adaptations and readouts). Finger ID measures single-press finger identification accuracy. Drift measures source-to-target 3D contact-centroid displacement on demonstrations.}
\label{tab:mainext}
\begin{tabular}{@{}lcccc@{}}
\toprule
Method & \shortstack{10\,mm\\acc.\,$\uparrow$} & \shortstack{Finger\\ID\,$\uparrow$} & \shortstack{Drift\\(mm)\,$\downarrow$} & \shortstack{Reading\\error\,$\downarrow$} \\
\midrule
OpenTac-style~\cite{opentac} & 0.620 & 0.794 & 24.7 & 0.86 \\
FACT-style (finger-sum)~\cite{fact} & 0.173 & 0.899 & 22.7 & 1.42 \\
VisTacAlign-style (task-fit)~\cite{vistacalign} & n/a & 0.446 & n/a & 1.13 \\
DFM (native ch.)~\cite{dfm} & 0.011 & 0.164 & 49.7 & 2.63 \\
CycleGAN (native ch.)~\cite{cyclegan} & 0.119 & 0.487 & 44.7 & 1.42 \\
GW matching~\cite{memoli2011,pot} & 0.023 & 0.244 & 43.2 & 1.14 \\
Sparsh-skin (frozen NN)~\cite{sparshskin} & 0.075 & 0.241 & n/a & n/a \\
\midrule
TouchHub & \textbf{0.731} & \textbf{0.915} & \textbf{14.7} & \textbf{0.60} \\
\bottomrule
\end{tabular}\\[2pt]
\parbox{\linewidth}{\scriptsize VisTacAlign-style fits per-task fingertip transport (extending 1D OT to remaining fingers). DFM and CycleGAN train on native channels across six human-glove directions. Sparsh-skin (frozen NN) retrieves the nearest cross-skin press using frozen official features and MANO coordinates. On our object-free 67-press fingertip subset from Matrix to Wuji~2, TouchHub and our hand-pose TactAlign-style~\cite{tactalign} adaptation score 0.857 and 0.75 on localization, and 0.945 and 0.93 on finger identification.}
\end{table}

\paragraph{Extended external baseline comparison and reproduction.}
\Cref{tab:mainext} compares \method{} against our taxel-space adaptations and readouts of published geometric, force-calibration, optimal-transport, self-supervised, and unpaired generative methods. Original Sparsh-skin~\cite{sparshskin} trains self-distilled 3D-coordinate encoders with magnetic-signal reconstruction on magnetic skins; because its frozen encoder outputs latent tokens rather than cross-skin resistive taxels, our cross-skin nearest-neighbor press retrieval over frozen official Sparsh-skin features and MANO coordinates localizes $0.075$ of presses within $10\,$mm. In our Gromov--Wasserstein (GW) baseline solved with POT~\cite{memoli2011,pot} over MANO geodesic intra-skin distances ($0.023$ localization, $43.2\,$mm drift), near-isometric finger branches cause cross-finger permutations, while our native-channel DFM~\cite{dfm} and CycleGAN~\cite{cyclegan} adaptations ($0.011$ and $0.119$ localization) fail without shared 3D surface geometry (vs.\ $0.074$ and $0.215$ on $\mathbf{s}_0$ in \cref{tab:main}). Original TactAlign~\cite{tactalign} constructs pseudo-pairs from separate demonstrations using fingertip pose, object pose, and contact state; on our object-free $67$-press fingertip rig subset from Matrix to Wuji~2, our hand-pose-only TactAlign-style adaptation reaches $0.75$ $10\,$mm accuracy ($0.93$ finger ID) versus $0.857$ ($0.945$) for \method{}.

For baseline reproduction, OpenTac-style~\cite{opentac} adapts OpenTac's overlap-based per-taxel redistribution by conserving $q_d$-normalized relative reading sums on MANO in place of load-cell Newton force calibration.
FACT-style (finger-sum)~\cite{fact} isolates per-finger normal-sum pooling for whole-hand taxel reconstruction by summing per-finger readings and distributing them uniformly across target channels on the same finger (original FACT calibrates taxels on a pneumatic bladder rig and forms 6D fingertip wrenches from normal force, center of pressure, and torque without reconstructing phalanx or palm taxels).
VisTacAlign-style~\cite{vistacalign} adapts VisTacAlign's per-task fingertip normal-force alignment (2D entropic OT on thumb--index fingertips, where original VisTacAlign zeroes uncontacted robot fingers) by extending 1D OT to the remaining three fingers ($1.13$ reading error).
Our FTP-1-style zone encoder~\cite{ftp1} implements FTP-1's per-sensor functional-slot design within our matched policy and reader backbones. Because original FTP-1 pretrains over $24$ slots ($15$ hand surface regions, $6$ force-torque slots absent on our hands, and $3$ reserved slots) without pretrained projections for our four resistive gloves or our $320$-channel pooled Sharpa force-grid and $143$-taxel XHand interfaces, this baseline attaches a dedicated learned zone encoder over hand surface regions to each glove and robot hand without cross-sensor translation (\cref{tab:policy}, \cref{fig:scaling}b).

% ------------------------------------------------------------------------------------------------
\section{Tracked MANO Evaluation Rig and Protocol}
\label{sec:suppdata}

\begin{figure}[h]
\centering
\includegraphics[width=\linewidth]{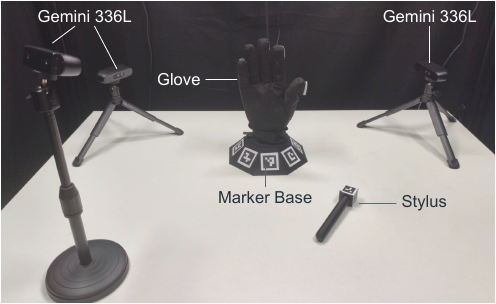}
\caption{\textbf{Tracked MANO evaluation rig.} A 3D-printed MANO mannequin hand wearing a tactile glove stands on a fiducial-marked base among three Gemini 336L tracking cameras, with the tracked $16\,$mm round-tip pressing stylus in front.}
\label{fig:rig}
\end{figure}

On the evaluation rig (\cref{fig:rig}), an optically tracked $16\,$mm round-tip stylus presses a 3D-printed rest-pose MANO right hand mounted on a fiducial-marked base across $144$ palm, proximal, middle, and distal sites across the four resistive rig skins. Rigid optical markers on the stylus body are calibrated into the MANO coordinate frame by optical tracking cameras (\cref{fig:rig}). Same-site reading pairs match presses within $3\,$mm whose within-sensor intensity ranks differ by at most $0.2$ ($1{,}140$ test pairs, taking the median $|\log|$ reading error per direction and the median across directions per seed in $12$-direction tables), evaluating same-site relative response consistency without load-cell force sensing; validation and test halves split spatially by hashing $12\,$mm surface cells. Two-finger pinch evaluations pair rank-matched ($\Delta\text{rank}\le 0.2$) thumb and opposing-finger contacts, requiring both finger centroids to fall within $10\,$mm of the ground-truth press tips. On unpaired demonstrations, source-to-target 3D centroid drift measures the Euclidean distance on MANO between source and translated active 3D centroids over shared regions $\mathcal{C}_{ab}$, while $12$ Manus joints identify untouched fingers ($>15\,$mm MANO surface clearance) for untouched-finger false activation (FA).

% ------------------------------------------------------------------------------------------------
\section{Network Implementation and Theoretical Analysis}
\label{sec:suppimpl}\label{sec:suppval}\label{sec:why}\label{sec:ident}\label{sec:suppproof}\label{sec:suppabl}\label{sec:suppsens}\label{sec:suppuvdplus}

\begin{figure*}[t]
\centering
\includegraphics[width=0.95\textwidth]{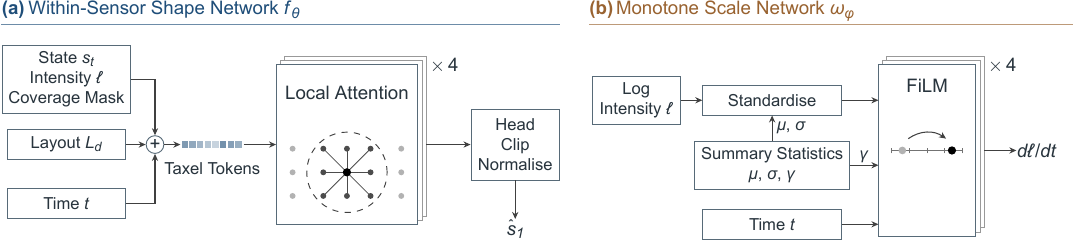}
\caption{\textbf{Footprint and scale networks.} (a)~$f_\theta$ uses neighboring taxel readings and their layout to reconstruct a normalized contact footprint. (b)~$\omega_\phi$ uses log intensity and sensor statistics to predict the rate of change $d\ell/dt$ along the calibration map.}
\label{fig:network}
\end{figure*}

\Cref{fig:network} illustrates the internal token and conditioning pathways of $f_\theta$ and $\omega_\phi$, while \cref{alg:train,alg:connect} detail pretraining and zero-retraining inference. Integration step counts ($4$ Euler steps for $f_\theta$, and a cached $256$-point monotone grid evaluated from $50$ Euler steps each way for $\omega_\phi$) were fixed on the validation half, and the test half was evaluated once.

\begin{algorithm}[t]
\caption{Training the two separate networks}
\label{alg:train}
\footnotesize
\begin{algorithmic}[1]
\Require Tactile skins with registered 3D layouts $\mathcal{L}_d$ and phase buckets $c$.
\State Compute each sensor's $\rho$, $q$, $\eta$, and full-skin quantiles $\mathbf{c}_d=\mathbf{c}_d(\mathcal{C}_d)$.
\Repeat
  \For{each sensor $d$} \Comment{within-sensor footprint restoration}
    \State Sample denoised window $\bar{\mathbf{x}}$ and footprint $\mathbf{s}_1=\bar{\mathbf{x}}/\|\bar{\mathbf{x}}\|_1$.
    \State Sample layout $d'$ and mask $\mathbf{m}$ to form $\mathbf{s}_0$ (\cref{eq:roundtrip}).
    \State Sample $t\sim\mathcal{U}(0,1)$, set $\mathbf{s}_t=(1-t)\mathbf{s}_0+t\mathbf{s}_1$, evaluate $\mathcal{L}^{d}_{\text{shape}}$ (\cref{eq:lloc}).
  \EndFor
  \State Sample $\{\ell_d\}$ in bucket $c$ with center $e$ and evaluate $\mathcal{L}_{\text{int}}$ (\cref{eq:lint}).
  \State Update $\theta$ from $\sum_d\mathcal{L}^{d}_{\text{shape}}$ and $\phi$ from $\mathcal{L}_{\text{int}}$.
\Until{convergence}
\end{algorithmic}
\end{algorithm}

\begin{algorithm}[t]
\caption{Connecting an unseen glove or robot skin $n$ and retargeting}
\label{alg:connect}
\footnotesize
\begin{algorithmic}[1]
\Require Frozen $f_\theta,\omega_\phi$, registered 3D layout $\mathcal{L}_n$, and unlabeled readings.
\State Extract idle baselines $\rho$, $q$, $\eta$ from unlabeled touch on $n$ ($0$ gradient steps).
\Statex \textbf{Retarget} window $\bar{\mathbf{x}}_a$ to sensor $b$ over $\mathcal{C}_{ab}=\mathcal{C}_a\cap\mathcal{C}_b$ (\cref{eq:translate}):
\State Compute shared-region quantiles $\mathbf{c}_a(\mathcal{C}_{ab}),\mathbf{c}_b(\mathcal{C}_{ab})$ once and map $\ell_{a\mid ab}\mapsto\ell_b=\Psi_{b\mid ab}(\Psi_{a\mid ab}^{-1}(\ell_{a\mid ab}))$ ($256$-pt cached grid).
\State If $\|\bar{\mathbf{x}}_a|_{\mathcal{C}_{ab}}\|_1{=}0$, \textbf{return} $\rho_b$; else transport $\mathbf{s}_0\propto\mathcal{G}_b\mathcal{S}_a(\bar{\mathbf{x}}_a|_{\mathcal{C}_{ab}})$ and run $f_\theta$ on $\mathcal{L}_b$ for $4$ Euler steps to obtain $\hat{\mathbf{s}}_1$.
\State \Return $W I_b\,\hat{\mathbf{s}}_1$ gated at $\eta_b$ plus resting median $\rho_b$.
\end{algorithmic}
\end{algorithm}

\paragraph{Surface transport and training objectives.}
Subtracting channel $i$'s idle median $\rho_i$ and dividing by sensor $a$'s 99.9th-percentile contact range $q_a$ gives normalized source readings $\tilde{x}_{a,i}=(x_{a,i}-\rho_i)/q_a$. Splatting $\tilde{\mathbf{x}}_a$ onto MANO vertices inside $\mathcal{C}_a$ and averaging over target channel $j$'s patch $w_{jv}$ defines zero-weight \emph{3D surface transport} ($\mathcal{G}_b\mathcal{S}_a$):
\begin{equation}
[\mathcal{S}_a\tilde{\mathbf{x}}_a]_v=\frac{\sum_i\tilde{x}_{a,i}\,k_\sigma(v,\mathbf{p}_i)}{\sum_i k_\sigma(v,\mathbf{p}_i)},\qquad
[\mathcal{G}_b\mathbf{f}]_j=\frac{\sum_v w_{jv}f_v}{\sum_v w_{jv}},
\label{eq:transport}
\end{equation}
for $v\in\mathcal{C}_a$ ($0$ outside $\mathcal{C}_a$), with MANO geodesic Gaussian kernel $k_\sigma$ ($\sigma{=}3\,$mm bridges $8$--$14\,$mm inter-taxel gaps without Voronoi aliasing). Using 90th-percentile idle noise floors $\eta_j$, denoised readings $\bar{x}_{\tau j}=(x_{\tau j}-\rho_j)\,\mathbf{1}[x_{\tau j}-\rho_j>\eta_j]$ are decomposed into
\begin{equation}
\bar{\mathbf{x}}=W I\,\mathbf{s},\qquad I=\tfrac{1}{W}\|\bar{\mathbf{x}}\|_1,\qquad \mathbf{s}\ge 0,\;\|\mathbf{s}\|_1=1.
\label{eq:sourcedecomp}
\end{equation}
Following linear-interpolant direct-iteration endpoint prediction~\cite{indi} along $\mathbf{s}_t=(1-t)\mathbf{s}_0+t\mathbf{s}_1$ ($W{=}8$), our covered-channel simplex projection $\Pi$ defines the endpoint and velocity:
\begin{equation}
\hat{\mathbf{s}}_1=\Pi\big(\mathbf{s}_t+f_{\theta}(\mathbf{s}_t,\ell,t;\mathcal{L}_d)\big),\qquad
\mathbf{v}_{\theta}=\frac{\hat{\mathbf{s}}_1-\mathbf{s}_t}{1-t}.
\label{eq:endpoint}
\end{equation}
Constructing within-sensor round-trip degradation pairs~\cite{zssr} through layout $d'$ and applying further corruption~\cite{ambientdiffusion} ($5\%$ neighbor crosstalk and random segment masking on one third of samples) gives
\begin{equation}
\mathbf{s}_0\propto\mathcal{G}_d\big(\mathbf{m}\odot\mathcal{S}_{d'}\,\mathcal{G}_{d'}\,\mathcal{S}_d\bar{\mathbf{x}}\big),
\label{eq:roundtrip}
\end{equation}
trained under our $L_1$ objective on covered channels $\mathcal{R}$:
\begin{equation}
\mathcal{L}^{d}_{\text{shape}}=\E_{t,\mathbf{s}_0}\big\|\mathcal{R}\odot(\hat{\mathbf{s}}_1-\mathbf{s}_1)\big\|_1.
\label{eq:lloc}
\end{equation}
For scale calibration over any region $\mathcal{C}\subseteq\mathcal{C}_d$, writing $\ell_d(\mathcal{C})=\log(1+\tfrac{1}{W}\|\bar{\mathbf{x}}_d|_{\mathcal{C}}\|_1)$, quantiles $\mathbf{c}=(\mu,\sigma,\gamma)$ of active $\ell_d(\mathcal{C})$, and $u=(\ell-\mu)/\sigma$, our scalar ODE and Jacobian of $\Psi(e;\,\mathbf{c}):e\mapsto\ell$ are
\begin{equation}
\omega_\phi(\ell,t;\mathbf{c})=\sigma\,\tilde{\omega}_\phi\big(\tfrac{\ell-\mu}{\sigma},\,t,\,\gamma\big),
\label{eq:omega}
\end{equation}
\begin{equation}
\frac{\partial \Psi(e;\,\mathbf{c})}{\partial e}=\sigma\exp\!\Big(\int_0^1 \partial_u\tilde{\omega}_\phi\big(u(t),t,\gamma\big)\,dt\Big)>0,
\label{eq:monotone}
\end{equation}
using conditional flow-matching velocity regression~\cite{otcfm} through a shared latent hub~\cite{flowbind} against our pooled phase-bucket centers $e$ with full-skin $\mathbf{c}_d=\mathbf{c}_d(\mathcal{C}_d)$ and $u_d=(\ell_d-\mu_d)/\sigma_d$:
\begin{equation}
\mathcal{L}_{\text{int}}=\textstyle\sum_{d}\E\big|\tilde{\omega}_{\phi}((1-t)e+tu_d,t,\gamma_d)-(u_d-e)\big|^2.
\label{eq:lint}
\end{equation}
With $\mathcal{C}_{ab}=\mathcal{C}_a\cap\mathcal{C}_b$, $\Psi_{d\mid ab}(e)=\Psi(e;\,\mathbf{c}_d(\mathcal{C}_{ab}))$, and $4$-step restoration $\Phi_b$, retargeting active shared-region windows ($\|\bar{\mathbf{x}}_a|_{\mathcal{C}_{ab}}\|_1>0$) before idle gating gives
\begin{equation}
\begin{aligned}
\hat{\mathbf{x}}_b&=W I_b\Phi_b(\mathbf{s}_0;\ell_b),\\
\ell_b&=\Psi_{b\mid ab}(\Psi_{a\mid ab}^{-1}(\ell_{a\mid ab})),\\
\mathbf{s}_0&\propto\mathcal{G}_b\mathcal{S}_a(\bar{\mathbf{x}}_a|_{\mathcal{C}_{ab}}).
\end{aligned}
\label{eq:translate}
\end{equation}

\paragraph{Architecture and runtime.}
In $f_\theta$ (\cref{fig:network}a), four local-attention blocks (width $128$, $4$ heads) sum embeddings of each taxel's 8-frame state $\mathbf{s}_t$, $\log(1+\cdot)$, binary coverage mask, layout $\mathcal{L}_d$ (Fourier 3D position, surface normal, MANO segment weights, log neighbor density), $\ell$, and step $t$, attending strictly within $r{=}15\,$mm geodesic distance on MANO before simplex clipping and normalization. In $\omega_\phi$ (\cref{fig:network}b), four width-$256$ SiLU FiLM blocks standardize $\ell$ by $(\mu,\sigma)$ and modulate $d\ell/dt$ by $\gamma$ and $t$; by Liouville's trace formula (\cref{eq:monotone}), $\partial_e\Psi(e;\mathbf{c})>0$ holds analytically ($0.0\%$ order flips and $0.12\,$ms total inference per window on one L20 GPU with the cached $256$-point monotone grid; ${\sim}35\,$min/seed pretraining over $20$k steps at batch $256$, AdamW $10^{-3}$). Varying geodesic attention radius $r\in[10,25]\,$mm shifts $10\,$mm localization accuracy by at most $0.025$ and untouched-finger FA by at most $0.010$.

\paragraph{Proofs of spatial drift and monotone scale alignment.}
Let $c$ group unpaired windows by task, hand, progress, and intensity~\cite{dimension,dfm}, and suppose $F_\#\,p_a(\cdot\mid c)=p_b(\cdot\mid c)$ for all $c$.

\begin{observation}[Spatial displacement under distribution matching]
\label{obs:main-drift}
Any map $F$ satisfying $F_\#\,p_a(\cdot\mid c)=p_b(\cdot\mid c)$ incurs mean contact-centroid drift at least $W_1(P_a^c,P_b^c)$ as in \cref{eq:drift-bound}, because $(\mathrm{loc}(\mathbf{x}),\mathrm{loc}(F(\mathbf{x})))$ forms a valid Kantorovich coupling of $P_a^c$ and $P_b^c$~\cite{peyre2019}.
\end{observation}

\begin{observation}[Shared-region monotone scale calibration]
\label{prop:total}
Suppose $I_d=g_d(Z)$ over $\mathcal{C}_a\cap\mathcal{C}_b$ increases strictly in grasp load $Z\sim\nu_d$ with continuous load CDF $F_{Z,d}$ and induced reading CDF $F_d=F_{Z,d}\circ g_d^{-1}$. Under 1D monotone quantile transport~\cite{peyre2019}, $T=F_b^{-1}\circ F_a=g_b\circ T_\nu\circ g_a^{-1}$ with $T_\nu=F_{Z,b}^{-1}\circ F_{Z,a}$ satisfies $|T(x)-g_b(g_a^{-1}(x))|\le\mathrm{Lip}(g_b)\,\|T_\nu-\mathrm{id}\|_\infty=\mathrm{Lip}(g_b)\,W_\infty(\nu_a,\nu_b)$ with zero order flips from unlabeled marginals alone. While idealized continuous 1D rectified flows recover monotone OT couplings~\cite{rectifiedflow,otcfm,hertrich2025}, our practical calibrator approximates this map with finite phase-bucket centers $e$ and three-quantile conditioning $\mathbf{c}_d(\mathcal{C}_{ab})$ (empirical accuracy in \cref{sec:ablation}).
\end{observation}

% ------------------------------------------------------------------------------------------------
\section{Visuomotor Policy Protocol}
\label{sec:suppdown}\label{sec:supppolicy}\label{sec:suppmisc}

We train an independent visuomotor policy for each robot hand and manipulation task (\cref{tab:policyproto}). Before policy training, frozen \method{} converts human glove episodes offline once into native $8$-frame policy input windows: $165$ capacitive slots ($143$ active 3D taxels) on XHand 1 Pro~\cite{xhand}, and $320$ pooled channels ($300$ active cells after masking $20$ uninstrumented corners, obtained by block-averaging the Euclidean norm of each fingertip's $60{\times}60{\times}3$ SDK force field into an $8{\times}8$ grid) on Sharpa W01~\cite{sharpa}. Because conversion runs offline prior to training, robot deployment uses no extra network modules and incurs zero runtime latency.

\begin{table}[ht]
\centering\footnotesize
\setlength{\tabcolsep}{3.5pt}
\caption{Robot policy setup and training. Episode and rollout counts follow the order paper cup, whiteboard, light bulb.}
\label{tab:policyproto}
\begin{tabular}{@{}lcc@{}}
\toprule
Specification & XHand 1 Pro & Sharpa W01 \\
\midrule
Overhead RGB input & $240{\times}320$ & $240{\times}427$ \\
Proprioception / action & $28$-D ($7{+}21$) & $29$-D ($7{+}22$) \\
Native tactile channels & $165$ ($143$ active) & $320$ ($300$ active) \\
Action chunking & \multicolumn{2}{c}{32 predicted, 16 executed (30\,Hz data)} \\
Closed-loop control rate & $30\,$Hz & $15\,$Hz \\
\midrule
Policy network & \multicolumn{2}{c}{$6$-layer Diffusion Policy ($10$ steps)} \\
Optimizer and LRs & \multicolumn{2}{c}{AdamW ($10^{-4}$ policy, $10^{-5}$ ResNet)} \\
Batch size & \multicolumn{2}{c}{64 single-source, 96 co-trained} \\
Robot to human samples & \multicolumn{2}{c}{2 to 1 in co-training} \\
LR schedule & \multicolumn{2}{c}{10k warmup steps, then $10^{-4}$} \\
Training steps & \multicolumn{2}{c}{235k--430k (validation plateau)} \\
Hardware and wall time & \multicolumn{2}{c}{One RTX 4090 (24\,GB), about 12--24\,h} \\
\midrule
Robot demos ($N_{\text{rob}}$) & $82$ / $84$ / $79$ & $44$ / $62$ / $60$ \\
Retained human demos & $132$ / $133$ / $150$ & $131$ / $132$ / $150$ \\
Rollouts per method & $20$ / $20$ / $10{\times}3$ & $30$ per task \\
\bottomrule
\end{tabular}
\end{table}

\paragraph{Policy architecture and sensory encoders.}
Each policy is a 6-layer Transformer Diffusion Policy~\cite{diffusionpolicy} (width $256$, $4$ heads, adaLN-Zero, $10$ denoising steps) with an auxiliary $+8$/$+16$-frame robot touch prediction head (weight $0.5$). Overhead RGB frames (\cref{tab:policyproto}) pass through a GroupNorm ResNet-18 ($0.95$ random crop, color jitter); training applies modality dropout of $40\%$ (camera), $10\%$ (wrist state), and $15\%$ (tactile tokens). Policies predict $32$-step relative wrist-delta and joint chunks and execute $16$ steps ($30\,$Hz XHand, $15\,$Hz Sharpa).

Robot-only, \emph{Human only}, \emph{Human touch masked}, threshold, and \method{} policies share one shallow native-taxel input layer: a per-channel temporal MLP ($8{\to}32{\to}8$) followed by a two-layer MLP (${\to}256{\to}128$) with $10\%$ channel dropout and 99th-percentile quiet-window noise-floor gating (\emph{Human touch masked} masks all tactile tokens from human demonstrations and omits their auxiliary touch loss). The FTP-1-style zone encoder~\cite{ftp1} instead attaches separate per-sensor zone encoders without cross-sensor translation.

\paragraph{Optimization and training schedule.}
Every policy trains on one $24\,$GB RTX 4090 GPU with AdamW ($10^{-4}$ policy LR, $10^{-5}$ ResNet LR, weight decay $10^{-4}$, clip $1.0$), batch size $64$ (single-source) or $96$ ($2{:}1$ robot-to-human co-training), and a $10$k warmup to $10^{-4}$ until validation plateau ($<2\%$ change over $20$k steps, $235$k--$430$k total, ${\sim}12$--$24\,$h).

\paragraph{Demonstrations and closed-loop evaluation.}
Robot datasets comprise $82$/$84$/$79$ XHand and $44$/$62$/$60$ Sharpa episodes (cup/whiteboard/bulb; \cref{tab:devices}); speed filtering retains $132$/$131$ Crocket cup, $133$/$132$ Matrix whiteboard, and $150$/$150$ Juqiao bulb human episodes pairing raw overhead human-hand RGB from the shared workspace camera with calibrated 6-DoF wrist-tracker deltas and Manus/EMF fingertip-IK joint targets. On held-out robot contact frames ($341$ XHand cup, $4{,}827$ Sharpa bulb), frame-shuffled touch raises contact-action $L_1$ error by $+32.9\%$ on XHand cup and $+6.9\%$ on Sharpa bulb (compounding across multi-turn rolling) under \method{}, vs.\ $+8.8\%$ / $+4.4\%$ for thresholding and $+6.0\%$ / $+0.4\%$ for robot-only.

Autonomous policies sample from shared randomized initial-pose distributions across $20$ XHand cup/whiteboard rollouts, $10$ rollouts per XHand bulb budget, and $30$ Sharpa rollouts per method and task (\cref{tab:policy}, retaining the first $30$ valid trials after excluding pre-contact safety-stop or sensor-initialization aborts). Pooled across XHand bulb budgets, \method{} reaches $25/30$ versus $19/30$ for the zone encoder ($p{=}0.14$), $17/30$ for \emph{Human touch masked} ($p{=}0.047$), $17/30$ for robot-only ($p{=}0.047$), and $13/30$ for thresholding ($p{=}0.0028$). On Sharpa bulb screwing, \method{} reaches $28/30$ versus $15/30$ for \emph{Human touch masked} ($p{=}3.7{\times}10^{-4}$), $14/30$ for thresholding and the zone encoder ($p{=}1.5{\times}10^{-4}$), $12/30$ for robot-only ($p{=}1.9{\times}10^{-5}$), and $9/30$ for \emph{Human only} ($p{=}5.5{\times}10^{-7}$; two-sided Fisher exact tests).

\fi

\end{document}